\documentclass[11pt]{article}
\usepackage[preprint]{acl}

\usepackage{times}
\usepackage{courier}
\usepackage{latexsym}
\usepackage[T1]{fontenc}
\usepackage[utf8]{inputenc}
\usepackage{microtype}
\usepackage{graphicx}
\usepackage{amsmath}
\usepackage{array}
\usepackage{multirow}
\usepackage{booktabs}
\usepackage{enumitem}
\usepackage{flafter}
\usepackage{placeins}

\title{IntentSum: User Intent Summarization from GUI Trajectories with Lightweight Text Models}

\author{
  Yirui Zhan,
  Ji Deng,
  Jun Gao\thanks{Corresponding author.}
  \\
  Key Laboratory of High Confidence Software Technologies, CS, Peking University, China \\
  \texttt{\{zhanyirui,deng\_ji\}@stu.pku.edu.cn,gaojun@pku.edu.cn}
}

\begin{document}

\maketitle

\begin{abstract}
Summarizing user intent from historical GUI interactions is a key capability for building personalized user memory, enabling applications such as proactive recommendation and personalized assistance. But existing approaches often rely on computationally expensive multimodal models. Yet, many GUI trajectories contain useful intent cues in textual UI elements, while user actions help identify the most relevant information. Thus we introduce \textbf{IntentSum}, which combines local optical character recognition (OCR) with a small text encoder--decoder to infer the goal fully offline. Its action-guided OCR differencing records newly visible or updated text after an interaction on the same page. With only 247M parameters, FLAN-T5-base (247M) achieves an average relative BiFact F1 improvement of 4.1\% over larger baselines. End-to-end inference takes 1.014 seconds per trajectory on a single RTX A6000, making IntentSum 2.5$\times$ faster than the 7B baseline. The source code is available at: https://github.com/marlcplhra/IntentSum.
\end{abstract}

\begin{figure}[!t]
\raggedleft
\includegraphics[width=0.99\columnwidth]{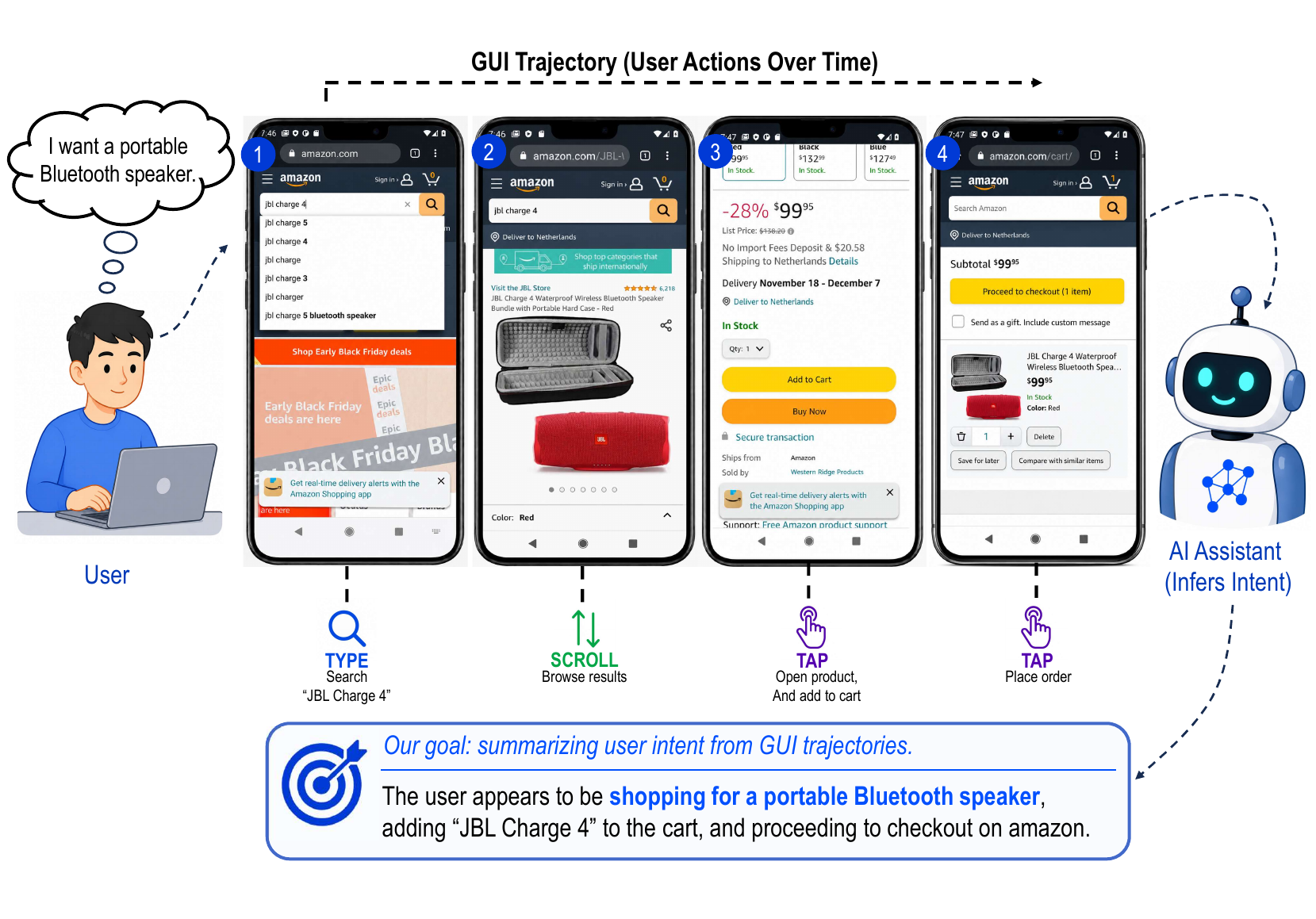}
\caption{Given a GUI trajectory of historical screens and actions, the agent should generate a concise natural-language description of the user's underlying goal.}
\label{fig:teaser}
\end{figure}

\section{Introduction}

To help a user recall or resume an activity, a personal assistant must infer what the user was trying to accomplish from past interactions. Most GUI agents start with an explicit instruction and choose actions to carry it out~\cite{hong2024cogagent,chen2025guicourse,xu2026mobile}. A personal assistant observing a past session faces the inverse problem. It observes the screens and actions and must infer the underlying goal, which it could later recall or use to offer help~\cite{berkovitch2025identifying,cohen2025small,zhang2025summact}.

Inferring user intent from GUI trajectories is challenging for two reasons. First, a single screen may contain multiple plausible action targets, making it difficult to determine which elements are relevant to the user's goal. Although an action reveals which control the user selected, the intent behind that choice may only become clear from the resulting screen. Second, GUI trajectories often contain substantial redundancy, as much of the interface remains unchanged across consecutive screens as the user navigates toward a goal~\cite{li2024effects}. In contrast, newly revealed or updated UI elements can provide more informative cues about the user's intent than the text that persists across screens.

Existing methods address this problem by interpreting screenshots or breaking a long interaction into smaller units. Large multimodal language models can infer goals directly from screenshots and actions~\cite{berkovitch2025identifying}. To make long trajectories easier to process, \citet{cohen2025small} summarize individual interactions before predicting a session-level goal. Other approaches generate intermediate subgoals~\cite{zhang2025summact}, learn visual representations of onscreen activity~\cite{fu2025ui}, or identify relevant events in noisy GUI streams~\cite{chai2026pira}. However, these approaches do not necessarily avoid redundant screen processing. For example, when a user expands a menu or edits a field, reinterpreting the entire screen may require processing many UI elements that remain unchanged from the previous interaction.

We hypothesize that, for many GUI tasks, the text an action selects or reveals provides enough evidence to infer the goal. A page title establishes where the interaction takes place. A search string identifies the item of interest. A tap on one of several labeled options shows which one the user pursued. These cues suggest a way to summarize a trajectory with a small text model, provided the input preserves the relationship between a user's action and its visible consequence.

\begin{figure*}[!t]
\centering
\includegraphics[width=0.99\textwidth]{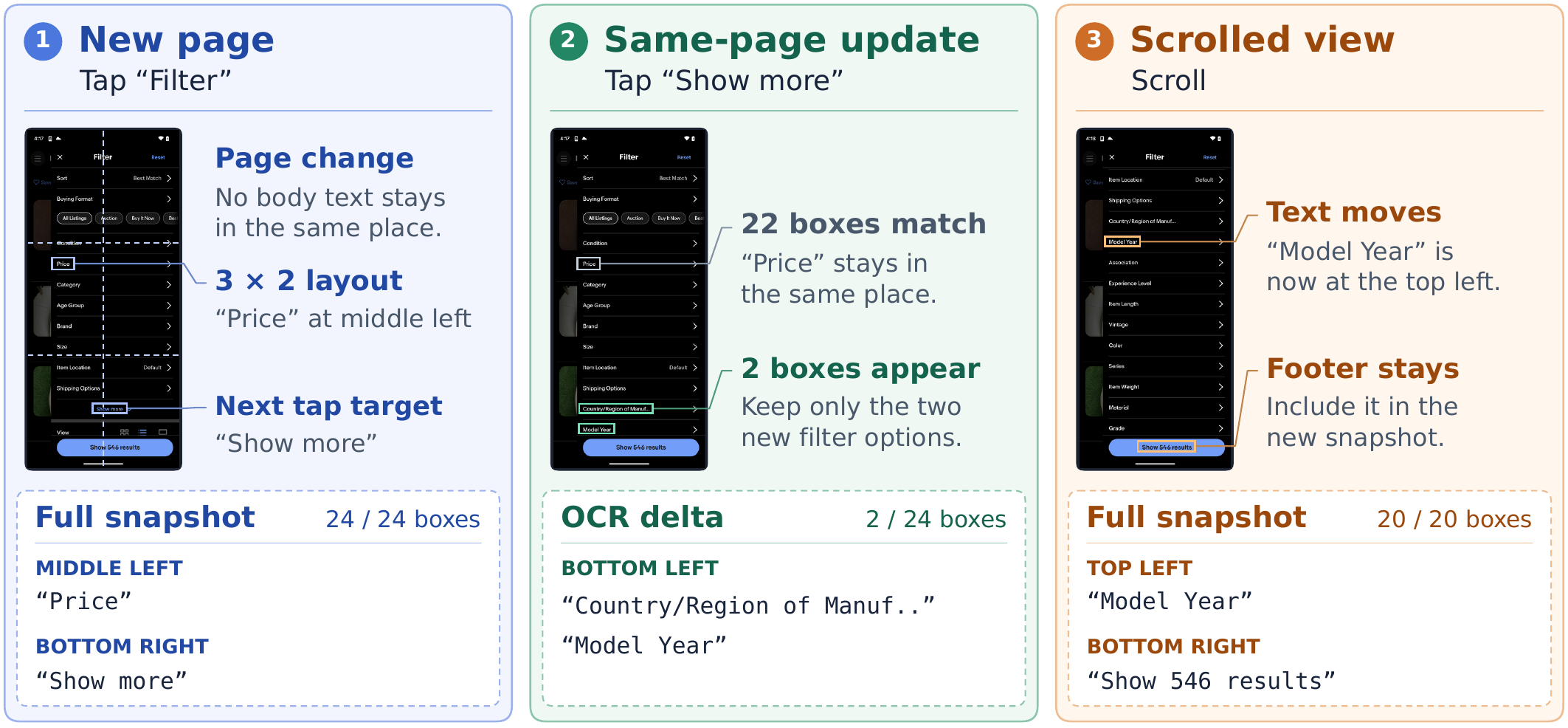}
\caption{Action-guided OCR differencing in three consecutive interactions from AndroidControl (episode 2553). Opening the filter page produces a snapshot. Expanding the list adds two options while 22 text boxes match the previous screen. Scrolling produces a fresh snapshot, including the footer that remains in place. Dashed boxes show excerpts of the model input. Counts give the number of OCR boxes written over the number available after cleaning each screen.}
\label{fig:architecture}
\end{figure*}

The amount of screen text needed to interpret an action depends on how the interface changes afterward. Figure~\ref{fig:architecture} illustrates this with two consecutive taps. Tapping \emph{Filter} opens a new panel, requiring a full snapshot to capture the available options. By contrast, tapping \emph{Show more} expands a list within the same panel. OCR detects 24 text boxes on the resulting screen, but 22 match those on the preceding screen at the same or nearly the same positions. Only two new options appear. Recording these two options rather than repeating the entire screen preserves the information revealed by the action while avoiding redundant text.

\textsc{IntentSum} uses this distinction to give a text encoder--decoder a chronological account of what each action did. It records the initial screen text, then pairs each action with a local text update or a snapshot after scrolling or changing pages. Coarse region labels preserve where the user acted and where text appeared. From this history, a fine-tuned T5 model generates a single description of the user's goal.

We make three contributions.
\begin{itemize}
    \item We introduce action-guided OCR differencing for GUI intent summarization. A same-page update records the text an action revealed, while a fresh snapshot after a scroll or page change supplies the context for subsequent actions.
    \item We demonstrate fully offline GUI intent inference with a small text encoder--decoder. Screenshots and typed queries stay on the local machine throughout OCR and summary generation. 
    \item We evaluate goal recovery on AitZ~\cite{zhang2024android}, AndroidControl~\cite{li2024effects}, and MemGUI-3K~\cite{liu2026memgui}, and take a full experiment of the contribution of screen updates. Replacing full snapshots with page updates reduces mean input length by 12.9\% and raises BiFact~\cite{caduri2025bi} F1 from 0.499 to 0.520. 
\end{itemize}

\section{Method}

\subsection{Overview}

\textsc{IntentSum} pairs each action with the screen text it reveals so that a small encoder--decoder can infer the user's goal from a text history. A search results page may list several products, prices, and filters. A tap identifies one of these as the focus of an interaction, and the following screen shows which choices then became available. The sequence of such choices supplies evidence about what the user wanted to accomplish over the whole session.

How much screen text the model needs is often related to what an action changes. A tap can move the user to a new page, where the model needs a fresh account of the available controls. A tap can also reveal one more option on a familiar page, where a short update suffices. We use correspondences between consecutive screens to distinguish these cases. A scroll explicitly signals that the user is viewing another part of the page, even if a fixed header is still visible. And a typing action often leaves the user on the same page, while potentially triggering suggestions in a search bar.

\subsection{Task Formulation}

The task is to infer a single natural-language goal $y$ from a recorded GUI trajectory $\mathcal{T}$. At step $i$, the user takes action $a_i$ on screen $I_i$. Its record supplies the action type and may include a location or a string entered in a text field. When the next screen $I_{i+1}$ is observed, it serves two roles in interpreting the trajectory. It shows the visible outcome of $a_i$ and the controls available when the user makes the next choice.

We express a trajectory with $T$ actions as a text input $x=f(\mathcal{T})$ that preserves the order in which the user encounters and acts on screen content. Let $S_0$ describe the initial screen, $A_i$ the action on screen $I_i$, and $U_{i+1}$ its visible outcome. The input takes the form
\[
x = [S_0,\,(A_0,U_1),\,\ldots,\,(A_{T-1},U_T)].
\]
An option name may first appear in $U_i$ when a menu opens and later in $A_i$ when the user selects it. Modeling $p_\theta(y \mid x)$ over the full sequence allows the model to connect each action with the screen content and interpret these observations in the context of subsequent user choices. Each trajectory requires one reference intent for supervision.

\subsection{OCR-Based Trajectory Representation}

In many GUI interactions, on-screen text provides much of the evidence needed to infer a user's intent. We therefore use optical character recognition (OCR) to extract visible text from each screen and associate it with the corresponding user actions. We also encode the spatial layout of the screen at a coarse level, preserving where the recognized text and user actions appear. Together, these steps produce a text-based trajectory representation that captures both the content users encounter and how they interact with it.

\paragraph{Grounding an action on its source screen.}
We describe the target of an action using the text visible where the user interacted. Since both OCR elements and action locations have spatial coordinates, we can associate an action with relevant text using simple geometric rules. OCR produces a set $\mathcal{O}_i$ of recognized strings and their bounding boxes in normalized coordinates on screen $I_i$. For a tap, long press, or text entry with a location, we use the smallest box containing the action point. A user may tap the blank area beside a button label. When the point falls outside every box, we use up to two nearby labels in reading order. If no text is nearby, the action retains its coarse screen location. A typing action can also supply the query or value the user entered.

Grounding on the screen before the action distinguishes the control the user chose from other controls the action made available. For instance, the label \emph{Filter} identifies a tap on the search results page even after that control disappears. The panel that opens shows \emph{Price}, \emph{Condition}, and \emph{Show more}. Those labels describe the available options. A subsequent tap on \emph{Show more} supplies evidence that the user chose that particular control.

\paragraph{Expressing layout in text.}
Although recognized text captures the content of a screen, it does not explicitly preserve the spatial relationships between UI elements. We therefore retain layout information at a coarse granularity, allowing the model to distinguish where different elements appear without requiring a detailed representation of the screen geometry. Specifically, we divide the screen into three rows and two columns and assign each text box to the region containing its center. Within a region, we order rows from top to bottom and join fragments on each line from left to right. The same region names describe action locations, using the point the user touched. A wide button can therefore have its label in one region and the touch in another. A snapshot records all six regions and marks empty ones with \texttt{NONE}. A same-page update names only the regions with newly visible or updated text, locating each change without repeating the other region headings.

\subsection{Action-Guided Page Differencing}

\paragraph{Matching consecutive screens.}
To identify text that persists across an interaction, we match individual OCR elements by both wording and position before grouping them into regions. Two elements are candidates if their strings agree after whitespace normalization and their boxes substantially overlap or have nearby centers. We assign matches one-to-one, processing the closest centers first. Consider a shopping list with several copies of \emph{Brand New}. One old copy can account for one current copy, leaving a newly appearing instance elsewhere in the list available to record. A change to the text of an existing control likewise yields an unmatched string, even if its position stays fixed.

\paragraph{Choosing between a snapshot and an update.}
We refresh the visible text when the action or the OCR matches indicate that the summarizer needs new context. A match in the body of the screen supplies evidence of page continuity. Clocks and other status-bar items can persist across unrelated pages, so a match confined to the status area cannot establish continuity. When no body text matches, we record a new snapshot. A scroll also triggers a snapshot because it changes the visible portion of the page even when a header or footer stays in place.

After the initial snapshot establishes context, the following rule selects which visible elements to record for each observed outcome. Let $M_{i+1}$ be the set of matched elements on the resulting screen. We select
\begin{equation}
E_{i+1} =
\begin{cases}
\mathcal{O}_{i+1}, & \text{on refresh},\\
\mathcal{O}_{i+1}\setminus M_{i+1}, & \text{otherwise}.
\end{cases}
\end{equation}
A same-page update thus gives the model the controls and values newly visible at their current positions. It records a button's changed caption or a label that has moved beyond the matching tolerance. A label that disappears generates no text entry. If all elements match, we keep the action with the note \texttt{no new text}. An action for which the next screenshot is missing is marked as unobserved, preserving the distinction between an unchanged text observation and a missing one.

\paragraph{Reading the interaction history.}
The three interactions in Figure~\ref{fig:architecture} show when repeating a label helps locate it in a new view and when a short update suffices. Tapping \emph{Filter} leaves only a status-area match, so the filter panel opens with a snapshot of all 24 OCR elements. After the tap on \emph{Show more}, 22 of the 24 elements match. The history pairs the tap with two new strings under \texttt{BOTTOM LEFT}, one for country or region of manufacture and one for model year. On the subsequent scroll, four body elements still match. The new snapshot places \emph{Model Year} in the top left and retains the \emph{Show 546 results} button at the bottom.

Before line grouping, each same-page update omits the matched OCR elements, saving \(|M_{i+1}|\) elements from the input. In the illustrated example, 22 of the 24 OCR elements match the preceding screen and are therefore omitted, leaving only the two newly visible options to be recorded. By contrast, the two full snapshots retain all visible text, preserving the surrounding controls and content needed to interpret subsequent actions.


\subsection{Encoder-decoder Architecture}

Intent summarization maps a sequence of GUI actions and their associated screen observations to a concise natural-language description of the user's goal. This requires the model to integrate information distributed across the entire trajectory before generating the summary. We therefore adopt an encoder-decoder architecture rather than a decoder-only architecture. In particular, the encoder captures relationships between actions and screen updates across the entire interaction history. The decoder then attends to these encoded representations to generate the final intent description. This separation between input understanding and output generation aligns naturally with our summarization task, and is particularly suitable for compact models that must transform a potentially long interaction history into a concise textual goal.

For training, we prepend a short instruction describing the region labels and update format. Given an input trajectory ($x$) and its reference intent ($y$), the model is trained to minimize token-level cross-entropy over the target sequence.


\section{Experiments}

\begin{table*}[!t]
\centering
{\fontsize{9}{11}\selectfont
\setlength{\tabcolsep}{0.8pt}
\begin{tabular*}{\textwidth}{@{\extracolsep{\fill}}lr*{16}{r}@{}}
\toprule
& & \multicolumn{5}{c}{AitZ} & \multicolumn{5}{c}{AndroidControl} & \multicolumn{5}{c}{MemGUI-3K} & \multirow{2}{*}{Time} \\
\cmidrule(lr){3-7}\cmidrule(lr){8-12}\cmidrule(lr){13-17}
Method & Params & P & R & F1 & M. & Bi-NLI & P & R & F1 & M. & Bi-NLI & P & R & F1 & M. & Bi-NLI & \\
\midrule
\multicolumn{18}{@{}l}{\textit{Cloud-hosted large models}} \\
UI-to-Goal & -- & 43.6 & 57.7 & 0.439 & 0.336 & 0.258 & 52.0 & \textbf{67.4} & 0.519 & 0.406 & 0.303 & 53.0 & 33.3 & 0.360 & 0.203 & 0.045 & 17.479 \\
\midrule
\multicolumn{18}{@{}l}{\textit{Locally deployed large models (2B--8B)}} \\
Qwen3-VL CoT & 2B & 52.8 & 50.0 & 0.433 & 0.338 & 0.272 & 52.5 & 53.1 & 0.452 & 0.331 & 0.248 & 48.5 & 19.3 & 0.230 & 0.188 & 0.071 & 6.712 \\
Decomposed-FT & 8B & 65.7 & 66.1 & 0.596 & 0.439 & 0.395 & 60.6 & \underline{64.7} & \textbf{0.556} & 0.455 & \underline{0.329} & 66.1 & 61.5 & 0.612 & 0.567 & \textbf{0.313} & 11.548 \\
SummAct (OCR) & 7B & 67.4 & 67.6 & 0.632 & 0.667 & 0.488 & 42.3 & 33.1 & 0.305 & 0.346 & 0.191 & 41.4 & 37.3 & 0.349 & 0.386 & 0.092 & 2.534 \\
\midrule
\multicolumn{18}{@{}l}{\textit{Locally deployed small models (IntentSum, $<$300M)}} \\
T5-small & 60M & 67.8 & 68.1 & 0.631 & 0.684 & 0.495 & 51.5 & 42.9 & 0.398 & 0.443 & 0.262 & 64.5 & 57.4 & 0.583 & 0.543 & 0.231 & \textbf{0.863} \\
T5-base & 220M & \underline{72.6} & \underline{74.8} & \underline{0.699} & \textbf{0.716} & \underline{0.539} & \underline{62.0} & 52.8 & 0.505 & \textbf{0.493} & \textbf{0.333} & \textbf{69.7} & \underline{64.1} & \underline{0.650} & \textbf{0.589} & 0.304 & 0.988 \\
FLAN-T5-small & 77M & 69.5 & 71.4 & 0.667 & 0.703 & 0.514 & 51.0 & 41.2 & 0.388 & 0.436 & 0.255 & 65.3 & 59.5 & 0.597 & 0.547 & 0.241 & \underline{0.916} \\
FLAN-T5-base & 247M & \textbf{74.0} & \textbf{75.4} & \textbf{0.706} & \underline{0.715} & \textbf{0.564} & \textbf{62.4} & 53.9 & \underline{0.520} & \underline{0.491} & 0.326 & \underline{69.4} & \textbf{65.9} & \textbf{0.655} & \underline{0.580} & \underline{0.309} & 1.014 \\
\bottomrule
\end{tabular*}}
\caption{Intent summarization on three benchmarks. P, R and F1 are macro-averaged BiFact scores, with P and R in percent. M.\ denotes METEOR. Time is mean AitZ latency in seconds per trajectory (lower is better). Bold and underlining mark the best and second-best reported values in each metric column.}
\label{tab:main_results}
\end{table*}

\subsection{Experimental Setup}

\paragraph{Task and datasets.}
We evaluate whether a model can recover the original goal of a recorded interaction on three GUI benchmarks, following \citet{berkovitch2025identifying,cohen2025small}. The test sets contain 506 trajectories from Android in the Zoo (AitZ)~\cite{zhang2024android}, 1,543 from AndroidControl~\cite{li2024effects}, and 210 from MemGUI-3K~\cite{liu2026memgui}. We include MemGUI-3K specifically to assess our method's ability to recover intent from long interaction sequences. Its original trajectories are substantially longer on average than those of the other two benchmarks (Table~\ref{tab:dataset_statistics} in the appendix). We fine-tune a separate model on each benchmark. Appendix~\ref{sec:train_settings} gives the splits and training settings.

\paragraph{Comparison systems.}
We compare \textsc{IntentSum} with four baselines. UI-to-Goal ~\cite{berkovitch2025identifying} prompts a cloud model with screenshots and actions; our local Qwen3-VL-2B baseline uses chain-of-thought prompting; our implementation of Decomposed-FT ~\cite{cohen2025small} uses an 8B vision-language model to summarize individual screens before inferring the goal; and our OCR adaptation of SummAct~\cite{zhang2025summact} generates subgoals from interface text and trains a 7B model to summarize them. Further implementation details are provided in Appendix~\ref{app:train_and_compare}.

\paragraph{Evaluation.}
We evaluate whether a summary covers the requested goal and whether its details are supported by the reference. BiFact~\cite{caduri2025bi} measures the former with recall over reference facts and the latter with precision over predicted facts. We compute F1 per trajectory and average over trajectories. Because the LLM-based BiFact evaluator can produce different scores across repeated evaluations, we repeat all BiFact evaluations three times and report their mean. To provide stable reference measurements alongside BiFact, we additionally measure lexical overlap with METEOR~\cite{banerjee2005meteor} and bidirectional entailment (Bi-NLI) with the TRUE NLI model~\cite{honovich2022true}, following \citet{cohen2025small}. Appendix~\ref{app:metrics} gives the scoring procedure.

\begin{table*}[!t]
\centering
{\fontsize{9}{11}\selectfont
\setlength{\tabcolsep}{1pt}
\begin{tabular*}{\textwidth}{@{\extracolsep{\fill}}l*{9}{r}@{}}
\toprule
\multirow{2}{*}{Method} & \multicolumn{3}{c}{AitZ} & \multicolumn{3}{c}{AndroidControl} & \multicolumn{3}{c}{MemGUI-3K} \\
\cmidrule(lr){2-4}\cmidrule(lr){5-7}\cmidrule(lr){8-10}
 & Train (h) & OCR (s) & Model (s) & Train (h) & OCR (s) & Model (s) & Train (h) & OCR (s) & Model (s) \\
\midrule
UI-to-Goal & -- & -- & 17.479 & -- & -- & 27.35 & -- & -- & 25.798 \\
Qwen3-VL CoT (2B) & -- & -- & 6.712 & -- & -- & 6.438 & -- & -- & 11.774 \\
Decomposed-FT (8B) & 10.5 & -- & 11.548 & 18.4 & -- & 23.38 & 0.578 & -- & 16.283 \\
SummAct (OCR, 7B) & 2.322 & 0.957 & 1.578 & 15.808 & 1.615 & 1.243 & 2.746 & 9.294 & 2.979 \\
\midrule
\textsc{IntentSum} (T5-small) & 1.004 & 0.679 & 0.184 & 3.331 & 0.833 & 0.156 & 2.667 & 4.198 & 0.785 \\
\textsc{IntentSum} (T5-base) & 1.547 & 0.679 & 0.309 & 4.470 & 0.833 & 0.245 & 4.073 & 4.198 & 1.304 \\
\textsc{IntentSum} (FLAN-T5-small) & 0.908 & 0.679 & 0.238 & 2.732 & 0.833 & 0.190 & 2.730 & 4.198 & 0.890 \\
\textsc{IntentSum} (FLAN-T5-base) & 1.646 & 0.679 & 0.335 & 3.872 & 0.833 & 0.262 & 4.244 & 4.198 & 1.333 \\
\bottomrule
\end{tabular*}}
\caption{Training time in hours and inference time in seconds per trajectory. The Model column includes input preparation and generation. Timing protocol in Appendix~\ref{app:latency}.}
\label{tab:latency_cost}
\end{table*}

\subsection{Main Results}

In Table~\ref{tab:main_results}, the 247M-parameter FLAN-T5-base achieves the highest BiFact F1 among the main comparison systems on AitZ and MemGUI-3K. On AitZ, its 0.706 F1 exceeds SummAct by 0.074 with about one twenty-eighth as many summarizer parameters (247M versus 7B). On MemGUI-3K, its 0.655 F1 exceeds the 8B Decomposed-FT model by 0.043. On AndroidControl, Decomposed-FT reaches 0.556 F1 and FLAN-T5-base reaches 0.520. Recall accounts for this gap (64.7\% versus 53.9\%). Section~\ref{sec:reading_goals} examines one such omission in a price-comparison task.

\begin{table}[!t]
\centering
\small
\setlength{\tabcolsep}{2.3pt}
\begin{tabular}{@{}lrrrr@{}}
\toprule
 & & \multicolumn{3}{c}{BiFact} \\
\cmidrule(l){3-5}
Input variant & Tokens & P & R & F1 \\
\midrule
Full method & 1,260 & \textbf{0.624} & \textbf{0.539} & \textbf{0.520} \\
\midrule
Snapshot at every step & 1,447 & 0.602 & 0.521 & 0.499 \\
Omit action descriptions & 1,178 & 0.590 & 0.493 & 0.474 \\
Retain small OCR text & 1,261 & 0.621 & 0.538 & 0.517 \\
\bottomrule
\end{tabular}
\caption{Input ablations on 1,543 AndroidControl test trajectories. Each row below the full method changes one component. Tokens are averaged over trajectories before truncation to 4,096 tokens.}
\label{tab:module_ablation}
\end{table}

The encoder--decoder comparisons in Table~\ref{tab:main_results} show that increasing model size within each family improves F1 on all three benchmarks with the same OCR representation. On AndroidControl, for example, F1 rises from 0.388 with FLAN-T5-small to 0.520 with FLAN-T5-base. The smaller models are already competitive on AitZ, where T5-small (60M) reaches 0.631 F1, within 0.001 of the 7B SummAct baseline.

The AitZ results in Table~\ref{tab:main_results} show why lexical overlap alone can miss differences in goal coverage. T5-base and FLAN-T5-base are nearly tied on METEOR (0.716 and 0.715). FLAN-T5-base nevertheless achieves higher Bi-NLI (0.564 vs.\ 0.539) and recovers a larger share of the reference facts (75.4\% vs.\ 74.8\% recall).

\subsection{Training and Inference Cost}

OCR accounts for most of the local inference time for all four encoder--decoders on all three benchmarks (Table~\ref{tab:latency_cost}). On AitZ, FLAN-T5-base averages 1.014 seconds per trajectory after initialization. OCR takes 0.679 seconds, and preparing the input and generating the summary take another 0.335 seconds. On AndroidControl the corresponding times are 0.833 and 0.262 seconds, and on MemGUI-3K they are 4.198 and 1.333 seconds. OCR thus takes about two thirds of the total on AitZ and three quarters on AndroidControl and MemGUI-3K. Fine-tuning FLAN-T5-base took 1.65, 3.87, and 4.24 hours on AitZ, AndroidControl, and MemGUI-3K, respectively, on two GPUs.

\subsection{Which Parts of the Trajectory Input Matter?}
\label{sec:supplementary_experiments}

Three input ablations test which information a small summarizer needs from the trajectory (Table~\ref{tab:module_ablation}). We train each variant on the same AndroidControl split. Replacing updates with a full snapshot repeats text already visible on that page. Hiding the action description preserves the action's role in selecting the update but removes the explicit link to what the user did. Retaining small text in over-budget inputs adds one token to the average prompt and changes F1 from 0.520 to 0.517.

\begin{table}[!t]
\centering
\small
\setlength{\tabcolsep}{2.8pt}
\begin{tabular}{@{}rrrrr@{}}
\toprule
 & & \multicolumn{2}{c}{Mean input tokens} & \\
\cmidrule(lr){3-4}
Updates & Traj. & Full screens & IntentSum & Saved (\%) \\
\midrule
0 & 224 & 1,143 & 1,162 & $-1.6$ \\
1 & 306 & 1,084 & 1,017 & 6.2 \\
2 & 334 & 1,316 & 1,185 & 10.0 \\
$\geq$3 & 679 & 1,774 & 1,439 & 18.9 \\
\bottomrule
\end{tabular}
\caption{When does page differencing save tokens? We group the 1,543 AndroidControl test trajectories by the number of same-page updates. Each row compares both encodings on the same trajectories before truncation. Savings are relative to full-screen OCR snapshots.}
\label{tab:compression_updates}
\end{table}

\begin{table}[!t]
\centering
\small
\setlength{\tabcolsep}{3.5pt}
\begin{tabular}{@{}lrrr@{}}
\toprule
Screen position in the input & P & R & F1 \\
\midrule
No region labels & \textbf{0.636} & 0.535 & 0.519 \\
$3\times1$ region labels & 0.621 & 0.533 & 0.510 \\
$3\times2$ region labels (ours) & 0.624 & \textbf{0.539} & \textbf{0.520} \\
$3\times3$ region labels & 0.606 & 0.514 & 0.493 \\
Normalized $(x,y)$ coordinates & 0.605 & 0.528 & 0.498 \\
\bottomrule
\end{tabular}
\caption{Encoding screen position for FLAN-T5-base on AndroidControl. All variants use the full training set and the same OCR matching rules.}
\label{tab:screen_layout}
\end{table}

\paragraph{How often does a tap change the view?}
The test trajectories illustrate why both the action and the text shared across screens matter when deciding how much to record. Of 5,074 AndroidControl taps, 3,008 (59.3\%) produce local updates and 2,066 (40.7\%) produce fresh snapshots. Conversely, body text still matches the preceding screen after 956 of 1,211 scrolls (78.9\%). A fixed control can account for this match even as the user scrolls to new content, which motivates refreshing the snapshot after a scroll.

\paragraph{Length and accuracy.}
Table~\ref{tab:module_ablation} shows that recording only the changes on the same page shortens the input and improves intent F1 on AndroidControl. Across 1,543 test trajectories, differencing reduces the mean prompt length before truncation from 1,447 to 1,260 tokens (12.9\%) and the number of trajectories over the input limit from 20 to 15. F1 rises from 0.499 with full snapshots to 0.520 with differencing.

Trajectories with repeated actions on the same page offer the greatest opportunity to reuse previously text (Table~\ref{tab:compression_updates}). We count each same-page update, including those that reveal no new text. With zero updates, both encodings record identical screen text, and \textsc{IntentSum}'s instruction add about 18 tokens per trajectory. With one update, differencing saves 6.2\%. With three or more, it saves 335 tokens on average (18.9\%).

\paragraph{What actions add.}
The action description gives the model evidence about which control or value mattered to the user. In Table~\ref{tab:module_ablation}, hiding it shortens the input further, yet recall falls from 0.539 to 0.493 and F1 from 0.520 to 0.474. The update can show several labels at once. Knowing what the user selected or entered helps distinguish the target from the surrounding text.

\begin{table}[!t]
\centering
\small
\setlength{\tabcolsep}{4pt}
\begin{tabular}{@{}rrrrr@{}}
\toprule
Share & Training trajectories & P & R & F1 \\
\midrule
10\% & 1,359 & 0.533 & 0.424 & 0.398 \\
25\% & 3,399 & 0.579 & 0.473 & 0.453 \\
50\% & 6,797 & 0.595 & 0.486 & 0.468 \\
100\% & 13,594 & 0.624 & 0.539 & 0.520 \\
\bottomrule
\end{tabular}
\caption{Effect of training set size on AndroidControl. FLAN-T5-base uses the same six-region input and the same 1,543 test trajectories at every training size.}
\label{tab:training_size}
\end{table}

\begin{table*}[!t]
\centering
\small
\setlength{\tabcolsep}{4pt}
\begin{tabular}{@{}lrrrrrrrrr@{}}
\toprule
\multirow{2}{*}{Model} & \multicolumn{3}{c}{AitZ} & \multicolumn{3}{c}{AndroidControl} & \multicolumn{3}{c}{MemGUI-3K} \\
\cmidrule(lr){2-4}\cmidrule(lr){5-7}\cmidrule(lr){8-10}
 & P. & R. & F1 & P. & R. & F1 & P. & R. & F1 \\
\midrule
Qwen3-0.6B & \textbf{0.750} & 0.689 & 0.671 & 0.554 & 0.485 & 0.457 & \textbf{0.748} & \textbf{0.702} & \textbf{0.708} \\
Qwen3.5-0.8B & 0.672 & 0.685 & 0.634 & 0.543 & 0.474 & 0.445 & 0.708 & 0.651 & 0.657 \\
GPT-2 medium & 0.727 & 0.747 & 0.693 & 0.608 & 0.503 & 0.489 & 0.672 & 0.632 & 0.626 \\
\midrule
FLAN-T5-base & 0.740 & \textbf{0.754} & \textbf{0.706} & \textbf{0.624} & \textbf{0.539} & \textbf{0.520} & 0.694 & 0.659 & 0.655 \\
\bottomrule
\end{tabular}
\caption{Backbone comparison on the same OCR and action text. Bold marks the highest BiFact score in each column.}
\label{tab:decoder_replacement}
\end{table*}

\subsection{Layout, Visual Context, and Training Data}
\label{sec:layout_data}

\paragraph{How should the model read position?}
The six-region layout gives the highest F1 among the position encodings we tested (Table~\ref{tab:screen_layout}). All variants use coordinates internally to match OCR across screens. A finer grid ($3\times3$) yields 0.493. Replacing region names with normalized coordinates gives 0.498 even though the grouping and reading order stay the same.

\paragraph{What do visual summaries contribute?}
Adding visual descriptions changes average AndroidControl F1 by only 0.001. A frozen vision-language model describes neighboring screenshots, and the summarizer reads those descriptions alongside the action and OCR text. Precision rises from 0.624 to 0.628, recall from 0.539 to 0.547, and F1 from 0.520 to 0.521. The gain is smaller than those from recording actions and differencing pages (Table~\ref{tab:module_ablation}), although a description can supply decisive visual evidence in individual cases (Appendix~\ref{app:visual-failure}).

\paragraph{Training data.}
More training examples help the model recover additional goal details from the same form of screen evidence. With the six-region input fixed, increasing the training set from 1,359 to 13,594 trajectories raises AndroidControl F1 from 0.398 to 0.520 and recall from 0.424 to 0.539 (Table~\ref{tab:training_size}).

\subsection{Different Backbones}
The same text representation supports both encoder--decoder and decoder-only models, with different backbones leading on different benchmarks (Table~\ref{tab:decoder_replacement}). FLAN-T5-base leads on AitZ and AndroidControl, where GPT-2 medium is the strongest decoder-only model (0.693 and 0.489 F1). On MemGUI-3K, Qwen3-0.6B reaches 0.708 F1, improving both precision (0.748 vs.\ 0.694) and recall (0.702 vs.\ 0.659) over FLAN-T5-base.

\subsection{Reading the Goal from Screen Updates}
\label{sec:reading_goals}

\begin{figure}[!t]
\centering
\includegraphics[viewport=0 1490 1080 1950,clip,width=0.8\columnwidth]{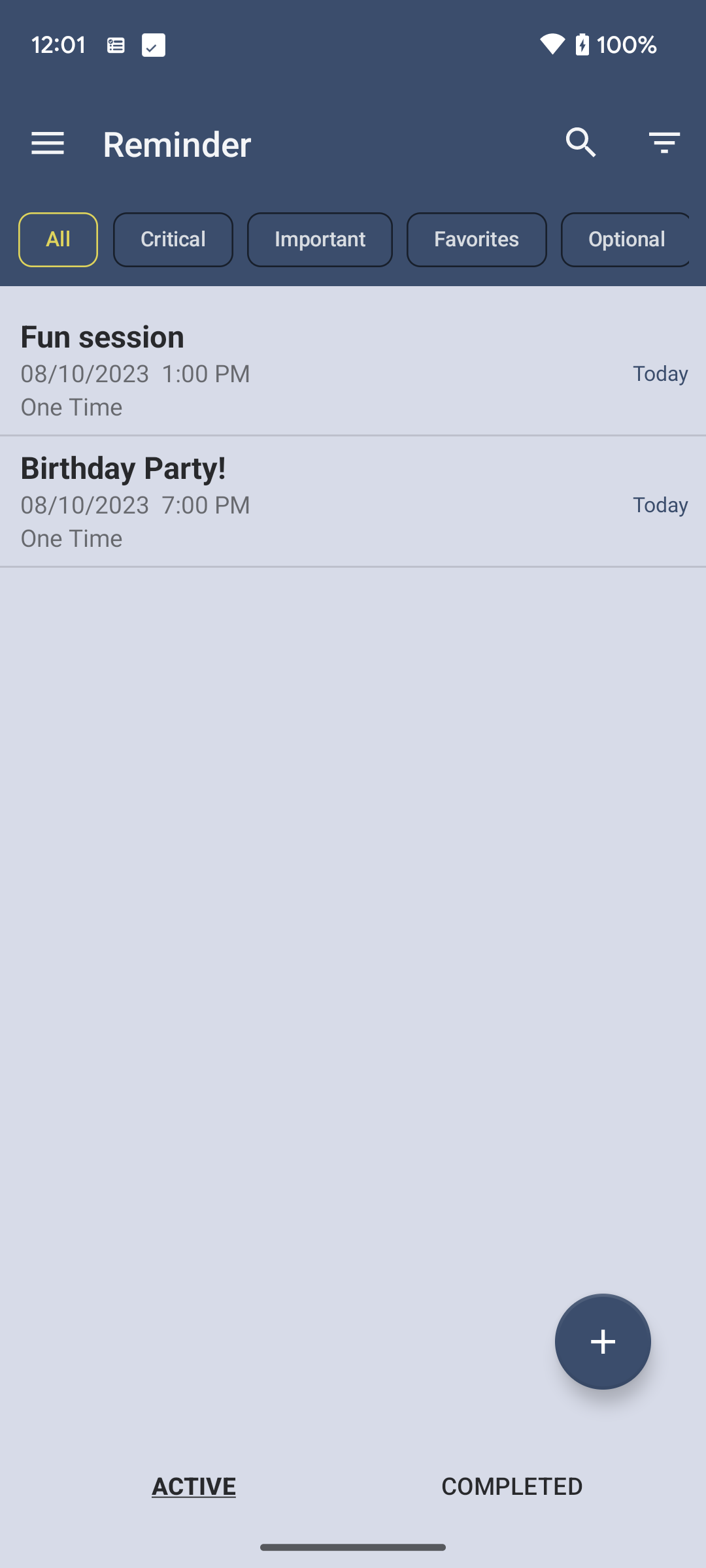}\par
\includegraphics[viewport=62 790 1018 1522,clip,width=0.73\columnwidth]{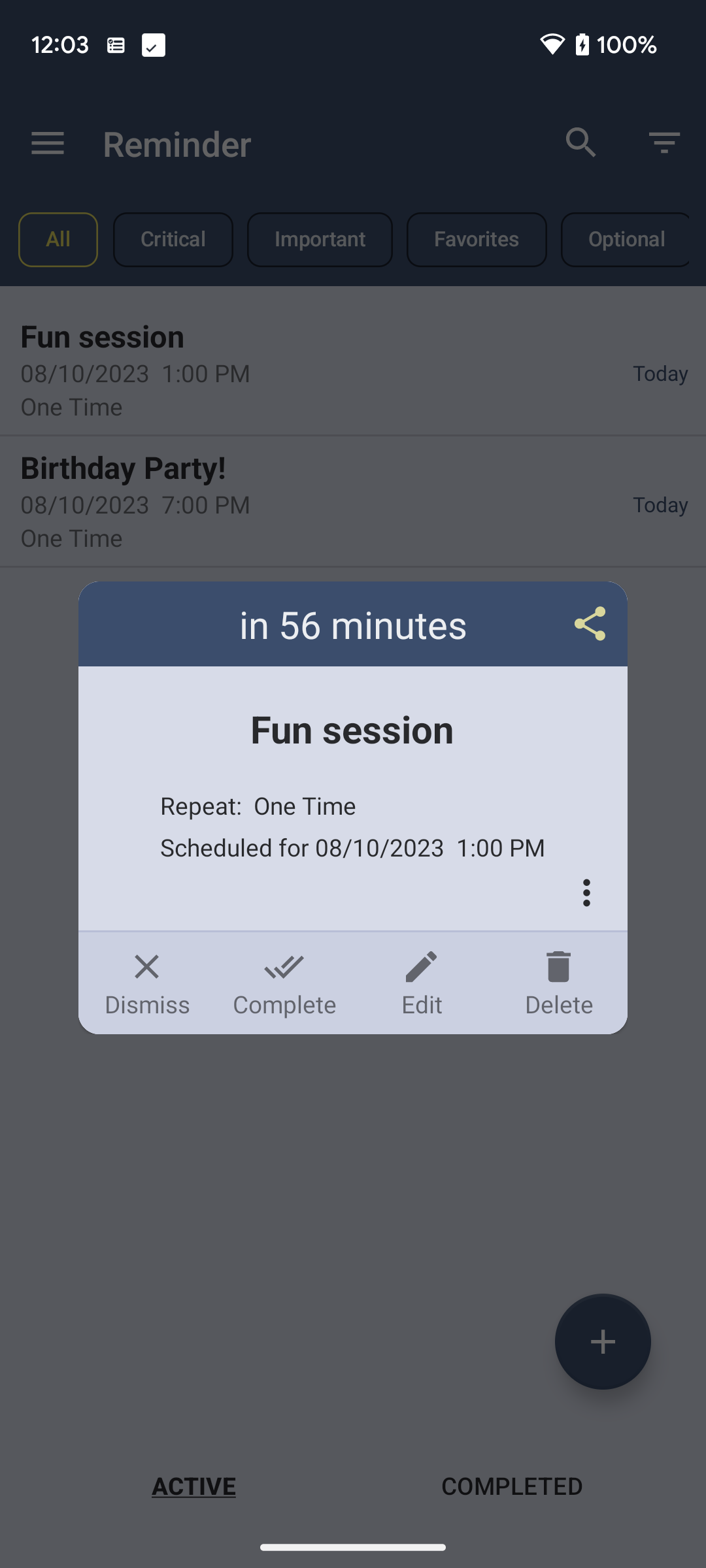}
\caption{Selecting a reminder. The list shows two names (top). Tapping one opens its controls (bottom), where \emph{Fun session} appears beside the available actions.}
\label{fig:reminder_example}
\end{figure}

\paragraph{Which reminder was deleted?}
Pairing a tap with the controls it opens helps identify which of two reminders the user deleted (Figure~\ref{fig:reminder_example}). The initial list contains \emph{Fun session} and \emph{Birthday Party!}. The user taps \emph{Fun session}, then \emph{Delete} and \emph{YES}. The final screen reports \emph{Reminder deleted} and still lists the birthday reminder. Full snapshots repeatedly show both names. The same-page update highlights the selected name when its controls appear, and the subsequent actions record the deletion. The full model names the correct reminder. Both the full-snapshot and the action-removal variants predict deletion of the birthday reminder.

\paragraph{Recovering the purpose of a search.}
A product name can identify the object of a search while leaving the user's purpose unresolved. For the trajectory excerpted in Figure~\ref{fig:architecture}, the full model predicts a search for a Grade 1 English willow cricket bat. The reference also asks for a price comparison across retailers. BiFact credits the product and its grade (precision 1.000), but the missing comparison leaves recall at 0.500.

\section{Related Work}

\paragraph{GUI Agents and UI Automation.}
GUI automation benchmarks provide paired instructions and actions that can also supervise intent understanding. Agents typically use the instruction to choose the next action~\cite{luo2025vimo,chen2025ui,xu2025mobilerl}. Benchmarks in this tradition include Mind2Web~\cite{deng2023mind2web}, Android in the Wild~\cite{rawles2023androidinthewild}, Android in the Zoo~\cite{zhang2024android}, AndroidControl~\cite{li2024effects}, and FingerTip 20K~\cite{yang2025fingertip}. For the inverse task, the completed trajectory becomes the input, and its original instruction supplies the goal to infer from the user's behavior.

\paragraph{Intent Understanding from GUI Trajectories.}
Prior work on GUI intent understanding studies both the evidence needed to infer a goal and how to combine that evidence over a session. \citet{berkovitch2025identifying} formulate goal identification as inverse UI automation and find a gap between multimodal LLMs and human performance. \citet{cohen2025small} summarize individual screens before predicting a session goal, and SummAct groups behavior into subgoals~\cite{zhang2025summact}. PIRA-Bench and GUIDE extend intent inference toward proactive assistance~\cite{chai2026pira,yang2026guide}. Our focus is how to express the evidence from a recorded interaction so that a small text model can infer its goal locally.

\paragraph{UI Screen Understanding and Efficient Trajectory Modeling.}
A screen representation for intent summarization must connect what a user can see with how the view changes after an action. Screen2Words~\cite{wang2021screen2words}, Screen2Vec~\cite{li2021screen2vec}, UIBert~\cite{bai2021uibert}, and Pix2Struct~\cite{lee2023pix2struct} model the text, layout, and visual appearance of interfaces. UI-JEPA learns representations of onscreen activity~\cite{fu2025ui}, while FC-MIR selects video frames for multimodal reasoning~\cite{yang2025fc}. \textsc{IntentSum} uses an action and the positions of matching text on consecutive screens to decide which words to retain, giving a sub-300M text encoder--decoder a record of what each interaction revealed.

\section{Conclusion}

Action-guided page differencing makes the visible effects of GUI interactions available to a fully offline encoder--decoder. Recording newly visible text on the same page and refreshing the snapshot after scrolling or navigation shortens AndroidControl prompts by 12.9\% and raises F1 from 0.499 to 0.520. With this representation, a 247M-parameter model achieves the highest F1 among our main comparison systems on AitZ and MemGUI-3K.

\clearpage
\section*{Limitations}

A text trajectory can miss the user's goal when the decisive evidence is visual or the same text supports several goals. Filling a smiley with yellow leaves the OCR text unchanged (Appendix~\ref{app:visual-failure}). Even a correctly recognized product name may identify what the user viewed without revealing the intended price comparison (Section~\ref{sec:reading_goals}).

The evaluation covers within-benchmark training and testing on English-language goals. Cross-language transfer and generalization to unseen applications remain open. 

\section*{Ethical Considerations}

Our experiments reuse existing trajectories and reference goals from AitZ~\cite{zhang2024android}, AndroidControl~\cite{li2024effects}, and MemGUI-3K~\cite{liu2026memgui}. Use and redistribution of these datasets and pretrained models remain subject to their original licenses and access conditions. GUI screenshots, typed text, and inferred goals can reveal sensitive personal information. The proposed OCR and summarization pipeline supports fully local inference, reducing the need to transmit interaction histories. Our cloud baseline and BiFact evaluation use external APIs: the former processes benchmark screenshots and actions, while the latter processes reference and predicted intents and their decomposed facts.

\bibliography{references}

@article{li2024effects,
  title={On the effects of data scale on ui control agents},
  author={Li, Wei and Bishop, William and Li, Alice and Rawles, Chris and Campbell-Ajala, Folawiyo and Tyamagundlu, Divya and Riva, Oriana},
  journal={Advances in Neural Information Processing Systems},
  volume={37},
  pages={92130--92154},
  year={2024}
}

@inproceedings{zhang2024android,
  title={Android in the zoo: Chain-of-action-thought for gui agents},
  author={Zhang, Jiwen and Wu, Jihao and Yihua, Teng and Liao, Minghui and Xu, Nuo and Xiao, Xiao and Wei, Zhongyu and Tang, Duyu},
  booktitle={Findings of the Association for Computational Linguistics: EMNLP 2024},
  pages={12016--12031},
  year={2024}
}

@article{chai2026pira,
  title={PIRA-Bench: A Transition from Reactive GUI Agents to GUI-based Proactive Intent Recommendation Agents},
  author={Chai, Yuxiang and Tang, Shunye and Xiao, Han and Liu, Rui and Li, Hongsheng},
  journal={arXiv preprint arXiv:2603.08013},
  year={2026}
}

@article{yang2025fingertip,
  title={Fingertip 20k: A benchmark for proactive and personalized mobile llm agents},
  author={Yang, Qinglong and Li, Haoming and Zhao, Haotian and Yan, Xiaokai and Ding, Jingtao and Xu, Fengli and Li, Yong},
  journal={arXiv preprint arXiv:2507.21071},
  year={2025}
}

@article{yang2025fc,
  title={FC-MIR: A Mobile Screen Awareness Framework for Intent-Aware Recommendation based on Frame-Compressed Multimodal Trajectory Reasoning},
  author={Yang, Zhe and Sheng, Xiaoshuang and Zhang, Zhengnan and Wu, Jidong and Wang, Zexing and He, Xin and Xu, Shenghua and Xiong, Guanjing},
  journal={arXiv preprint arXiv:2512.19107},
  year={2025}
}

@inproceedings{zhang2025summact,
  title={Summact: Uncovering user intentions through interactive behaviour summarisation},
  author={Zhang, Guanhua and Ahmed, Mohamed Adel Naguib and Hu, Zhiming and Bulling, Andreas},
  booktitle={Proceedings of the 2025 CHI Conference on Human Factors in Computing Systems},
  pages={1--17},
  year={2025}
}

@article{caduri2025bi,
  title={Bi-Fact: A Bidirectional Factorization-based Evaluation of Intent Extraction from UI Trajectories},
  author={Caduri, Sapir and Efros, Anatoly and Kahlon, Noam and Cohen, Danielle and Halpern, Yoni and Dagan, Ido},
  journal={arXiv preprint arXiv:2502.13149},
  year={2025}
}

@inproceedings{berkovitch2025identifying,
  title={Identifying user goals from ui trajectories},
  author={Berkovitch, Omri and Caduri, Sapir and Kahlon, Noam and Efros, Anatoly and Caciularu, Avi and Dagan, Ido},
  booktitle={Companion Proceedings of the ACM on Web Conference 2025},
  pages={2381--2390},
  year={2025}
}

@inproceedings{fu2025ui,
  title={Ui-jepa: Towards active perception of user intent through onscreen user activity},
  author={Fu, Yicheng and Anantha, Raviteja and Vashisht, Prabal and Cheng, Jianpeng and Littwin, Etai},
  booktitle={Proceedings of the 33rd ACM Conference on User Modeling, Adaptation and Personalization},
  pages={224--233},
  year={2025}
}

@inproceedings{cohen2025small,
  title={Small Models, Big Results: Achieving Superior Intent Extraction through Decomposition},
  author={Cohen, Danielle and Halpern, Yoni and Kahlon, Noam and Oren, Joel and Berkovitch, Omri and Caduri, Sapir and Dagan, Ido and Efros, Anatoly},
  booktitle={Proceedings of the 2025 Conference on Empirical Methods in Natural Language Processing},
  pages={18780--18799},
  year={2025}
}

@inproceedings{wang2021screen2words,
  title={Screen2words: Automatic mobile ui summarization with multimodal learning},
  author={Wang, Bryan and Li, Gang and Zhou, Xin and Chen, Zhourong and Grossman, Tovi and Li, Yang},
  booktitle={The 34th Annual ACM Symposium on User Interface Software and Technology},
  pages={498--510},
  year={2021}
}

@article{bai2021uibert,
  title={Uibert: Learning generic multimodal representations for ui understanding},
  author={Bai, Chongyang and Zang, Xiaoxue and Xu, Ying and Sunkara, Srinivas and Rastogi, Abhinav and Chen, Jindong and others},
  journal={arXiv preprint arXiv:2107.13731},
  year={2021}
}

@inproceedings{li2021screen2vec,
  title={Screen2vec: Semantic embedding of gui screens and gui components},
  author={Li, Toby Jia-Jun and Popowski, Lindsay and Mitchell, Tom and Myers, Brad A},
  booktitle={Proceedings of the 2021 CHI Conference on Human Factors in Computing Systems},
  pages={1--15},
  year={2021}
}

@inproceedings{lee2023pix2struct,
  title={Pix2struct: Screenshot parsing as pretraining for visual language understanding},
  author={Lee, Kenton and Joshi, Mandar and Turc, Iulia Raluca and Hu, Hexiang and Liu, Fangyu and Eisenschlos, Julian Martin and Khandelwal, Urvashi and Shaw, Peter and Chang, Ming-Wei and Toutanova, Kristina},
  booktitle={International Conference on Machine Learning},
  pages={18893--18912},
  year={2023},
  organization={PMLR}
}

@article{xu2026mobile,
  title={Mobile-agent-v3.5: Multi-platform fundamental gui agents},
  author={Xu, Haiyang and Zhang, Xi and Liu, Haowei and Wang, Junyang and Zhu, Zhaozai and Zhou, Shengjie and Hu, Xuhao and Gao, Feiyu and Cao, Junjie and Wang, Zihua and others},
  journal={arXiv preprint arXiv:2602.16855},
  year={2026}
}

@inproceedings{hong2024cogagent,
  title={Cogagent: A visual language model for gui agents},
  author={Hong, Wenyi and Wang, Weihan and Lv, Qingsong and Xu, Jiazheng and Yu, Wenmeng and Ji, Junhui and Wang, Yan and Wang, Zihan and Dong, Yuxiao and Ding, Ming and others},
  booktitle={Proceedings of the IEEE/CVF conference on computer vision and pattern recognition},
  pages={14281--14290},
  year={2024}
}

@inproceedings{chen2025guicourse,
  title={Guicourse: From general vision language model to versatile gui agent},
  author={Chen, Wentong and Cui, Junbo and Hu, Jinyi and Qin, Yujia and Fang, Junjie and Zhao, Yue and Wang, Chongyi and Liu, Jun and Chen, Guirong and Huo, Yupeng and others},
  booktitle={Proceedings of the 63rd Annual Meeting of the Association for Computational Linguistics (Volume 1: Long Papers)},
  pages={21936--21959},
  year={2025}
}

@article{deng2023mind2web,
  title={Mind2web: Towards a generalist agent for the web},
  author={Deng, Xiang and Gu, Yu and Zheng, Boyuan and Chen, Shijie and Stevens, Sam and Wang, Boshi and Sun, Huan and Su, Yu},
  journal={Advances in Neural Information Processing Systems},
  volume={36},
  pages={28091--28114},
  year={2023}
}

@article{cui2026pp,
  title={PP-OCRv5: A specialized 5M-parameter model rivaling billion-parameter vision-language models on OCR tasks},
  author={Cui, Cheng and Zhang, Yubo and Sun, Ting and Wang, Xueqing and Liu, Hongen and Lin, Manhui and Zhang, Yue and Gao, Tingquan and Zhou, Changda and Liu, Jiaxuan and others},
  journal={arXiv preprint arXiv:2603.24373},
  year={2026}
}

@article{luo2025vimo,
  title={Vimo: A generative visual gui world model for app agents},
  author={Luo, Dezhao and Tang, Bohan and Li, Kang and Papoudakis, Georgios and Song, Jifei and Gong, Shaogang and Hao, Jianye and Wang, Jun and Shao, Kun},
  journal={arXiv preprint arXiv:2504.13936},
  year={2025}
}

@article{chen2025ui,
  title={UI-Ins: Enhancing GUI Grounding with Multi-Perspective Instruction-as-Reasoning},
  author={Chen, Liangyu and Zhou, Hanzhang and Cai, Chenglin and Zhang, Jianan and Tong, Panrong and Kong, Quyu and Zhang, Xu and Liu, Chen and Liu, Yuqi and Wang, Wenxuan and others},
  journal={arXiv preprint arXiv:2510.20286},
  year={2025}
}

@article{xu2025mobilerl,
  title={Mobilerl: Online agentic reinforcement learning for mobile gui agents},
  author={Xu, Yifan and Liu, Xiao and Liu, Xinghan and Fu, Jiaqi and Zhang, Hanchen and Jing, Bohao and Zhang, Shudan and Wang, Yuting and Zhao, Wenyi and Dong, Yuxiao},
  journal={arXiv preprint arXiv:2509.18119},
  year={2025}
}

@article{rawles2023androidinthewild,
  title={Androidinthewild: A large-scale dataset for android device control},
  author={Rawles, Christopher and Li, Alice and Rodriguez, Daniel and Riva, Oriana and Lillicrap, Timothy},
  journal={Advances in Neural Information Processing Systems},
  volume={36},
  pages={59708--59728},
  year={2023}
}

@article{yang2026guide,
  title={GUIDE: A Benchmark for Understanding and Assisting Users in Open-Ended GUI Tasks},
  author={Yang, Saelyne and Yu, Jaesang and Peng, Yi-Hao and Lin, Kevin Qinghong and Cho, Jae Won and Song, Yale and Kim, Juho},
  journal={arXiv preprint arXiv:2603.25864},
  year={2026}
}

@inproceedings{banerjee2005meteor,
  title={{METEOR}: An Automatic Metric for {MT} Evaluation with Improved Correlation with Human Judgments},
  author={Banerjee, Satanjeev and Lavie, Alon},
  booktitle={Proceedings of the ACL Workshop on Intrinsic and Extrinsic Evaluation Measures for Machine Translation and/or Summarization},
  year={2005},
  pages={65--72},
  url={https://aclanthology.org/W05-0909/}
}

@inproceedings{honovich2022true,
  title={{TRUE}: Re-evaluating Factual Consistency Evaluation},
  author={Honovich, Or and Aharoni, Roee and Herzig, Jonathan and Taitelbaum, Hagai and Kukliansy, Doron and Cohen, Vered and Scialom, Thomas and Szpektor, Idan and Hassidim, Avinatan and Matias, Yossi},
  booktitle={Proceedings of the 2022 Conference of the North American Chapter of the Association for Computational Linguistics: Human Language Technologies},
  pages={3905--3920},
  year={2022},
  doi={10.18653/v1/2022.naacl-main.287},
  url={https://aclanthology.org/2022.naacl-main.287/}
}

@article{liu2026memgui,
  title={{MemGUI-Agent}: An End-to-End Long-Horizon Mobile {GUI} Agent with Proactive Context Management},
  author={Liu, Guangyi and Wu, Gao and Liu, Congxiao and Zhao, Pengxiang and Liu, Liang and Li, Mading and Zhang, Qi and Wang, Mengyan and Guo, Liang and Liu, Yong},
  journal={arXiv preprint arXiv:2606.19926},
  year={2026},
  url={https://arxiv.org/abs/2606.19926}
}

\clearpage
\appendix
\section{Experimental Details}
\label{sec:train_settings}

\subsection{Data and Reference Intents}

Each benchmark supplies the reference goal for its trajectories. The train/development/test splits are 1,799/199/506 for AitZ, 13,594/137/1,543 for AndroidControl, and 1,769/197/210 for MemGUI-3K. For AitZ, we hold out 199 of the 1,998 training trajectories with seed 42 and use the original task instruction as the reference. For AndroidControl, we use the supplied validation and test splits and remove the app-name prefix from the cleaned intent when present. For MemGUI-3K, we retain trajectories with an explicit terminal success and a positive task evaluation, use the full task description as the reference, and draw 197 development trajectories from the filtered training pool. We remove memory-management actions and retain the released interaction screens, including the terminal screen.

Table~\ref{tab:dataset_statistics} summarizes the split sizes and original trajectory lengths. We use the released episode-length metadata for AitZ and AndroidControl and the recorded step count before memory-action removal for MemGUI-3K. AitZ's original lengths can include steps absent from its released annotations; AndroidControl's additional final screenshot is not counted as an action step.

\begin{table*}[!t]
\centering
\small
\begin{tabular*}{\textwidth}{@{\extracolsep{\fill}}l*{7}{r}@{}}
\toprule
 & \multicolumn{3}{c}{Number of trajectories} & \multicolumn{4}{c}{Original trajectory length (steps)} \\
\cmidrule(lr){2-4}\cmidrule(lr){5-8}
Dataset & Train & Dev. & Test & Mean & Median & Min. & Max. \\
\midrule
AitZ & 1,799 & 199 & 506 & 8.18 & 7 & 1 & 30 \\
AndroidControl & 13,594 & 137 & 1,543 & 5.49 & 5 & 1 & 91 \\
MemGUI-3K & 1,769 & 197 & 210 & 30.43 & 26 & 3 & 141 \\
\bottomrule
\end{tabular*}
\caption{Dataset statistics for the trajectories used in our experiments. Length statistics pool the training, development, and test splits and count original trajectory steps before preprocessing.}
\label{tab:dataset_statistics}
\end{table*}

We use the order of screenshots and actions to determine when an outcome is observable. AitZ captures the screen before each action, so we link an action to the following screen only when the original step indices are consecutive. We interpret a dual-point gesture as a tap if the normalized Euclidean distance between touch and lift is below 0.05 and as a scroll otherwise. AndroidControl also supplies a final screenshot, which makes the last action's outcome observable.

\subsection{OCR, Action Targets, and Input Length}

Normalized text boxes let us apply the same distance thresholds across screen sizes when matching text and identifying action targets. We run the English PP-OCRv5 recognizer~\cite{cui2026pp} with a detection resize limit of 960 pixels on the longer side, a box threshold of 0.3 and a recognition confidence threshold of 0.8. We enclose each detected text polygon in an axis-aligned box and divide its coordinates by screenshot width and height. Equal strings on adjacent screens can match if their boxes have intersection over union of at least 0.5 or if their centers differ by at most 0.02 on each axis. A match counts as evidence of page continuity when both boxes extend below the top 5.5\% of their screens. If an action point falls outside every text box, up to two boxes within a distance of 0.06 from the point to the box boundary can supply target text.

When a trajectory exceeds the input budget, we first use OCR line height to remove small text. A line is eligible if its height falls below 70\% of the median reference line height on its screen. Protected lines include action targets, page headings and short same-page updates. We insert any text string supplied by a native typing action after this filtering step. The final tokenization preserves the instruction prefix and the most recent trajectory content within 4,096 source tokens.

\begin{table*}[!t]
\centering
\small
\setlength{\tabcolsep}{2.4pt}
\begin{tabular*}{\textwidth}{@{\extracolsep{\fill}}lr*{12}{r}@{}}
\toprule
 & & \multicolumn{3}{c}{T5-small} & \multicolumn{3}{c}{T5-base} & \multicolumn{3}{c}{FLAN-T5-small} & \multicolumn{3}{c}{FLAN-T5-base} \\
\cmidrule(lr){3-5}\cmidrule(lr){6-8}\cmidrule(lr){9-11}\cmidrule(lr){12-14}
Task category & Traj. & P & R & F1 & P & R & F1 & P & R & F1 & P & R & F1 \\
\midrule
General & 156 & 86.1 & 86.3 & 0.849 & 90.1 & 90.0 & 0.888 & 85.6 & 87.6 & 0.852 & 91.0 & 91.7 & 0.900 \\
Web shopping & 140 & 63.6 & 75.8 & 0.640 & 67.1 & 82.0 & 0.705 & 62.6 & 80.6 & 0.668 & 70.0 & 86.1 & 0.736 \\
Install & 134 & 61.9 & 57.0 & 0.538 & 72.6 & 68.1 & 0.653 & 69.5 & 61.9 & 0.608 & 72.0 & 65.0 & 0.632 \\
Google apps & 76 & 48.7 & 36.3 & 0.330 & 46.9 & 42.1 & 0.383 & 49.1 & 38.3 & 0.388 & 50.2 & 40.4 & 0.383 \\
\midrule
Overall & 506 & 67.8 & 68.1 & 0.631 & 72.6 & 74.8 & 0.699 & 69.5 & 71.4 & 0.667 & 74.0 & 75.4 & 0.706 \\
\bottomrule
\end{tabular*}
\caption{Macro-averaged BiFact precision, recall, and F1 for four IntentSum backbones on the AitZ test set. P and R are in percent, matching Table~\ref{tab:main_results}. The overall row averages the 506 trajectories and reproduces the corresponding main-table results.}
\label{tab:aitz_categories}
\end{table*}

\subsection{Training and Comparison Systems}
\label{app:train_and_compare}

We fine-tune the T5 and FLAN-T5 models on two NVIDIA RTX A6000 GPUs using a shared optimization and checkpoint-selection procedure. We use AdamW with an initial learning rate of $5\times10^{-5}$, weight decay of 0.01, an effective batch size of eight trajectories, BF16 training and seed 42. We validate every 100 optimizer updates and at epoch boundaries. Five consecutive validation checks without improvement halve the learning rate. Training stops after 10 such checks or 30 epochs. We select the checkpoint with the lowest mean loss over reference tokens and use four-beam decoding with a target length limit of 500 tokens.

\paragraph{Baseline implementations.}
The two Google baselines, UI-to-Goal~\cite{berkovitch2025identifying} and Decomposed-FT~\cite{cohen2025small}, had no publicly released implementation code available for our experiments. We therefore implemented them ourselves, following the methods and prompts described in the original papers as closely as possible, with the model choices specified below.

For UI-to-Goal~\cite{berkovitch2025identifying}, we use \texttt{gpt-6-sol} on all three benchmarks. The local CoT baseline prompts Qwen3-VL-2B-Instruct with the screens and actions and evaluates its final intent. Our implementation of Decomposed-FT~\cite{cohen2025small} uses Qwen3-VL-8B-Instruct to summarize screen interactions and fine-tunes the session-level generation stage with LoRA. For SummAct~\cite{zhang2025summact}, we replace the accessibility-tree-derived interface text with OCR text extracted from screenshots, while retaining the two-stage subgoal-to-intent pipeline. This OCR adaptation uses Mistral-7B to generate intermediate subgoals followed by the overall intention.

\subsection{Scoring}
\label{app:metrics}
\label{app:binli}

\paragraph{BiFact.}
BiFact scores both the support for the claims in a prediction and its coverage of the reference goal~\cite{caduri2025bi}, following the fact-level comparison described in Section~5.3 of \citet{cohen2025small}. We use GPT-4o-2024-11-20 at temperature zero to decompose each reference into atomic facts. In a second call, the judge decomposes the prediction, checks each predicted fact against the original reference for precision, and checks each reference fact against the original prediction for recall. The judge receives the two intent strings and the reference facts, without screenshots or action histories. It considers synonyms, paraphrases, implicit information, and prerequisites under the rules in the prompts below. Each fact receives a binary label, \texttt{C} (correct or covered) or \texttt{M} (missing or unsupported), together with a reason.

For trajectory $i$, let $m_i$ and $k_i$ be the numbers of reference and predicted facts, and let $c_i^R$ and $c_i^P$ count the facts labeled \texttt{C} in the respective directions. We compute
\[
P_i = \frac{c_i^P}{k_i}, \qquad
R_i = \frac{c_i^R}{m_i}, \qquad
F_i = \frac{2P_iR_i}{P_i+R_i}.
\]
An empty predicted-fact list receives zero precision. F1 is zero when both precision and recall are zero. For each evaluation, we compute the macro-average of each metric over $N$ trajectories:
\[
(P,R,F1) = \frac{1}{N}\sum_{i=1}^{N}(P_i,R_i,F_i).
\]
Thus, F1 averages trajectory-level harmonic means rather than taking the harmonic mean of the aggregate precision and recall. To reduce variation from the LLM judge, we perform three BiFact evaluations on the same predictions and references and report the arithmetic mean of the three macro-averaged scores for each metric.

The full result comes from the final $3\times2$ run. The variant evaluations reuse reference decompositions and judgments of identical prediction--reference pairs within each benchmark. Each trajectory contributes once to the macro-average. We request JSON output in the second call with a maximum of 8,192 completion tokens, validate the labels and reference-fact coverage, and retry invalid responses without converting failures into zero scores.

\paragraph{BiFact prompts.}
The following are the prompt templates used in our evaluation. We substitute the reference and prediction for \texttt{\{gold\_intent\}} and \texttt{\{predicted\_intent\}}, and serialize the cached reference facts as a JSON list for \texttt{\{expert\_facts\_list\}}. Both calls use the same system message:

\begin{quote}
\raggedright\footnotesize\ttfamily
\setlength{\parindent}{0pt}
You are a precise and analytical evaluator. Follow the instructions strictly.\par
\end{quote}

\noindent\textbf{Call 1: Reference decomposition.}
\begin{quote}
\raggedright\footnotesize\ttfamily
\setlength{\parindent}{0pt}
Your task is to break down the given sentence into a list of facts.\par
Each fact should be a single atomic piece of information.\par
Line break between facts, no need to finish with a period.\par
\smallskip
Example:\par
Sentence: I went to the concert with my husband and 2 kids.\par
Facts:\par
I went to the concert\par
with my husband\par
with 2 kids\par
\smallskip
Example 2:\par
Sentence: Purchase a one-way ticket from NYC to LAX on Delta Airlines.\par
Facts:\par
Purchase a ticket\par
ticket is one-way\par
departs from NYC\par
arrives at LAX\par
airline is Delta Airlines\par
\smallskip
Sentence: \{gold\_intent\}\par
Facts:\par
\end{quote}

\noindent\textbf{Call 2: Prediction decomposition and bidirectional assessment.}
\begin{quote}
\raggedright\footnotesize\ttfamily
\setlength{\parindent}{0pt}
You're given an expert annotation, a predicted sentence, and a list of expert atomic facts derived from the expert annotation. Your task involves three stages:\par
\smallskip
Stage 1: Factoring the Predicted Sentence\par
Break down the predicted sentence into a list of predicted atomic facts, following these guidelines:\par
- Each fact should be a single piece of information expressed as a standalone sentence.\par
- Each fact should contain only one key concept, such as an action, an object, or a property.\par
- Break down complex facts into their simplest components.\par
- Ensure that each fact is as granular as possible and cannot be broken down further.\par
- Do not use conjunctions like "and" or connecting phrases like "it has".\par
- Use line breaks between facts.\par
- No need to finish with a period.\par
\smallskip
Stage 2: Expert Fact Coverage\par
For each expert fact, determine if it is present in the predicted sentence, considering synonyms, paraphrases, alternative expressions, user intent, and implicit information. If a predicted fact includes a prerequisite to an expert fact, consider the expert fact covered. Avoid making assumptions about specific items being included in general categories or sets unless explicitly stated.\par
\smallskip
Stage 3: Predicted Fact Accuracy\par
For each predicted fact, determine if it aligns with the expert annotation, considering synonyms, paraphrases, alternative expressions, user intent, and implicit information. If a predicted fact includes a prerequisite to an expert fact, consider the predicted fact as correct (C). Avoid making assumptions about specific items being included in general categories or sets unless explicitly stated.\par
\smallskip
JSON Output Structure:\par
\{\par
\hspace*{1.0em}"expert\_fact\_coverage": [\par
\hspace*{2.0em}\{\par
\hspace*{3.0em}"fact": "expert fact 1",\par
\hspace*{3.0em}"reasoning": "reasoning for why this fact is covered or not...",\par
\hspace*{3.0em}"label": "C"\par
\hspace*{2.0em}\}\par
\hspace*{1.0em}],\par
\hspace*{1.0em}"predicted\_fact\_accuracy": [\par
\hspace*{2.0em}\{\par
\hspace*{3.0em}"fact": "predicted fact 1",\par
\hspace*{3.0em}"reasoning": "reasoning for why this fact is correct or missing...",\par
\hspace*{3.0em}"label": "M"\par
\hspace*{2.0em}\}\par
\hspace*{1.0em}]\par
\}\par
\smallskip
Where the "label" can be:\par
- C (Correct): The fact is correctly covered/present in the predicted sentence/expert annotation.\par
- M (Missing): The fact is not covered/present in the predicted sentence/expert annotation, or it includes details not present in the predicted sentence/expert annotation.\par
\smallskip
Important:\par
When generating the JSON output, ensure that all double quotes within string values are properly escaped using a backslash (\textbackslash{}). Output ONLY valid JSON.\par
\smallskip
Expert Annotation: \{gold\_intent\}\par
Predicted Sentence: \{predicted\_intent\}\par
Expert Facts: \{expert\_facts\_list\}\par
\end{quote}

\paragraph{METEOR and Bi-NLI.}
We include METEOR and Bi-NLI primarily to provide stable reference scores alongside the variable LLM-based BiFact judgments: both use fixed scoring procedures without sampled judge responses. METEOR measures lexical agreement, while Bi-NLI tests whether the prediction and reference entail each other. We compute METEOR~\cite{banerjee2005meteor} on the original strings using Hugging Face Evaluate 0.4.1 and NLTK 3.8.1, with $\alpha=0.9$, $\beta=3$ and $\gamma=0.5$. For Bi-NLI, we follow \citet{cohen2025small} and score both premise--hypothesis orderings with the T5-XXL TRUE NLI checkpoint~\cite{honovich2022true}. We take the full-vocabulary probability of the entailment token \texttt{1} at the first decoder step. We average the two directions for each trajectory and then average over trajectories. We use FP32 without input truncation.

\subsection{Timing Protocol}
\label{app:latency}

Table~\ref{tab:latency_cost} reports elapsed training hours from complete runs. The twelve timed \textsc{IntentSum} runs include initialization, validation and checkpointing, and used two GPUs and early stopping. Prior OCR extraction was performed separately, as was SummAct's training-subgoal preparation. For Decomposed-FT on MemGUI-3K, the training entry is the recorded Trainer runtime of 2,082.220 seconds (0.578 hours), excluding model initialization and the preceding interaction-summary generation.

Our inference timings separate the cost of reading screen text from the cost of producing an intent for one trajectory. We draw 50 test trajectories each from AitZ, AndroidControl, and MemGUI-3K with seed 42. \textsc{IntentSum}, CoT and SummAct process the same trajectories individually after three untimed warm-up examples per stage. We exclude model loading. The OCR column measures text extraction. The model column includes all subsequent input preparation, tokenization and generation, including output-length retries for CoT and both SummAct generation stages.

\subsection{Ablation Designs}
\label{app:variants}

To measure the effect of training set size, we use nested AndroidControl subsets and evaluate each on the same development and test sets. The seeded sampling order balances application frequency and, within sufficiently frequent apps, trajectory length and the presence of text entry.

The layout and action ablations vary the information the summarizer can read. The unlabeled layout keeps coordinates for OCR matching and orders text globally. The numerical-position variant preserves the $3\times2$ grouping and text order and expresses positions as normalized coordinates rounded to three decimals. Removing explicit actions deletes their type, target, region and entered text from the model input while retaining the actions used to compute page updates.

We measure the length of each constructed prompt before truncation so the input cap does not hide differences between encodings. The FLAN-T5 token count includes the instruction, actions and special tokens and excludes padding.

For the decoder-only comparison, we use each model's native tokenizer and the same text representation, with limits of 4,096 source and 500 target tokens. Qwen3.5 uses its language component. For GPT-2 medium we extend the learned positional embeddings and causal mask to 4,608 positions. In the visual supplementation experiment, frozen Qwen3.5-0.8B produces text descriptions from neighboring screenshots and raw actions. We append them to the OCR and action text when training and evaluating a separate FLAN-T5-base model.

\subsection{Task Type and Trajectory Length on AitZ}
\label{app:task_categories}

Across the 506 AitZ test trajectories, all four backbones achieve their highest F1 on general tasks and their second highest on web shopping (Table~\ref{tab:aitz_categories}). General tasks include queries about the weather and local businesses. Shopping trajectories are the longest (median 13 actions) and have the most detailed references (median four BiFact facts, versus two in each other category). On shopping tasks, FLAN-T5-base recovers many requested details (0.861 recall) and also includes details beyond the reference (0.700 precision). The speaker search in Appendix~\ref{app:case-study} illustrates both tendencies.

Short trajectories can still be difficult to summarize. Google apps has the shortest trajectories (median seven actions) and the lowest F1 for every backbone. Its tasks include changing browser settings, managing notifications, and checking calendar events. General tasks and app installation both have a median of eight actions, yet FLAN-T5-base scores 0.900 F1 on the former and 0.632 on the latter.

\raggedbottom
\section{Qualitative Examples}
\label{app:case-study}

\subsection{Distinguishing Navigation from the Requested Outcome}
The Amazon speaker search illustrates why a typed query provides stronger evidence of the desired product than an adjacent suggestion. The user is asked to empty an Amazon cart and add a JBL Charge~4. The typing action specifies the model number, while the ensuing same-page update also lists the JBL Charge~5. Figure~\ref{fig:case_study_screens} shows the search and cart, and Figures~\ref{fig:speaker-frames-first}--\ref{fig:speaker-frames-last} show the full trajectory. The relevant input excerpt places the action directly above the suggestions.

\begin{quote}
\raggedright\footnotesize\ttfamily
8. After TYPE "jbl charge 4", these are added:\\
TOP LEFT:\\
"amazon"\\
"jbl charge 4"\\
"jbl charge 5"\\
\ldots
\end{quote}

FLAN-T5-base recovers the cart addition but merges two product names and misses the request to empty the cart. A tap on \emph{Add to Cart} opens a cart page with a subtotal and one item. The model predicts \emph{“View the shopping cart on amazon.com. Search for jbl charge 4,5 on amazon.com, select the first entry, and add it to the cart.”} BiFact credits one of four predicted facts and three of four reference facts (F1 0.375).

\noindent\begin{minipage}{\columnwidth}
\captionsetup{type=figure}
\centering
\includegraphics[viewport=0 587 540 1055,clip,width=0.89\columnwidth]{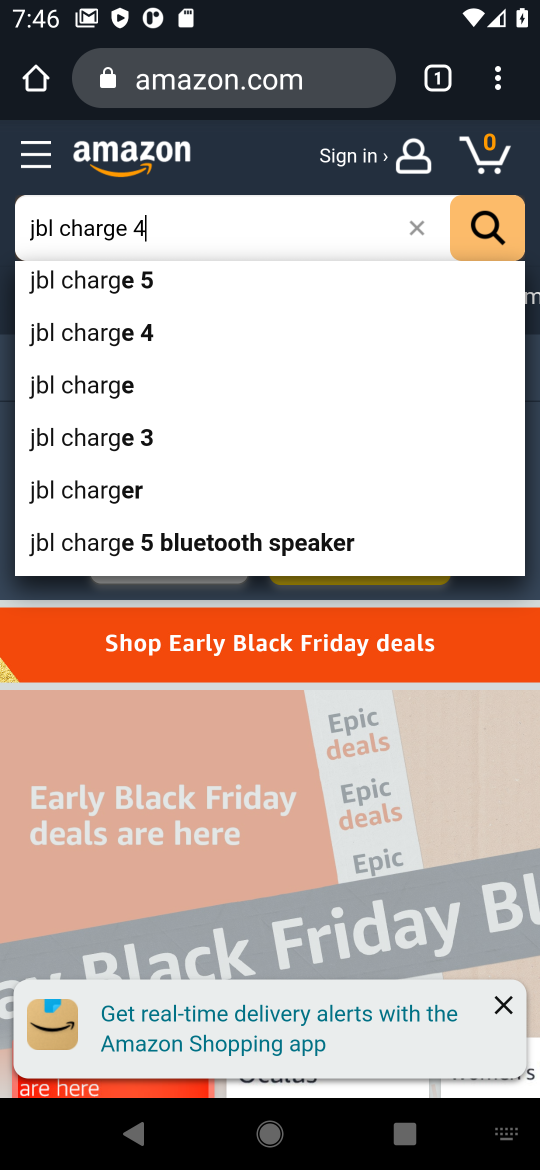}\par
\smallskip
\includegraphics[viewport=0 200 540 976,clip,width=0.89\columnwidth]{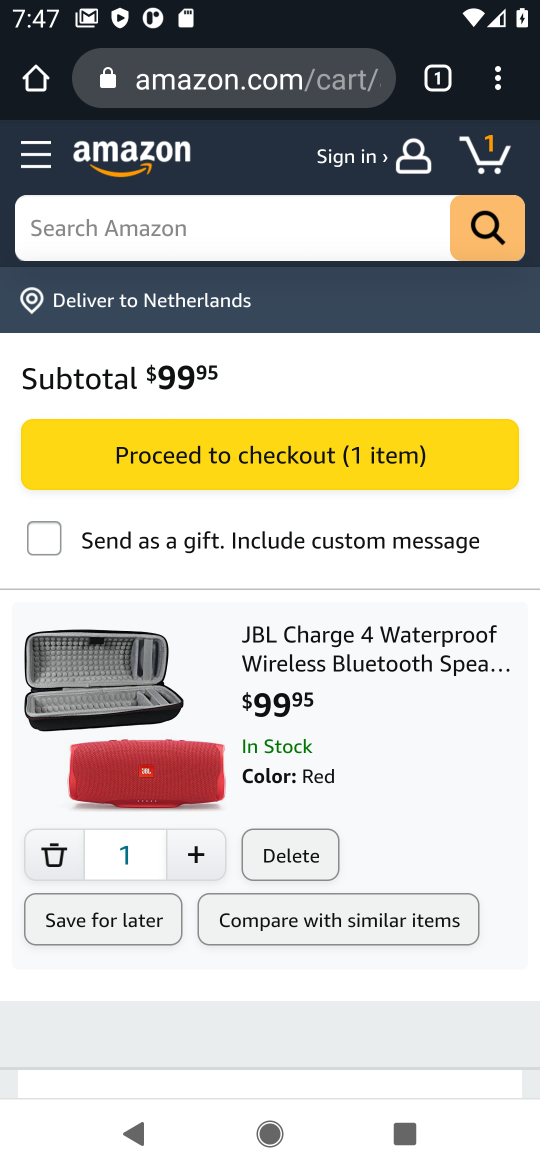}
\caption{Amazon search suggestions for the typed query \emph{jbl charge 4} include both Charge~5 and Charge~4 (top). The cart shows one JBL Charge~4 speaker (bottom).}
\label{fig:case_study_screens}
\end{minipage}\par

\clearpage
\subsection{A Color Change Invisible to OCR}
\label{app:visual-failure}

\begin{figure}[!htbp]
\centering
\begin{tabular}{@{}c@{\hspace{0.025\columnwidth}}c@{}}
\small Before the tap & \small After the tap \\
\includegraphics[width=0.475\columnwidth]{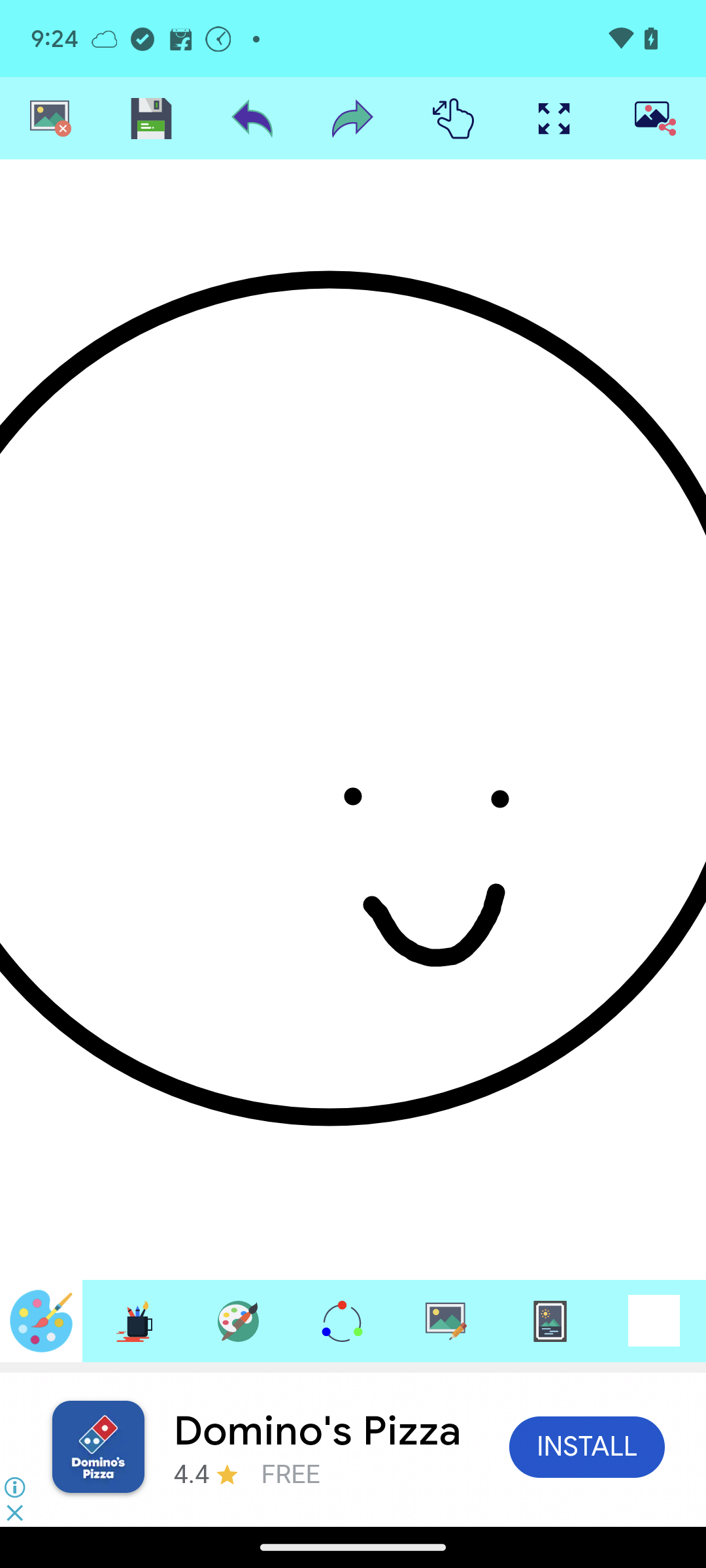} &
\includegraphics[width=0.475\columnwidth]{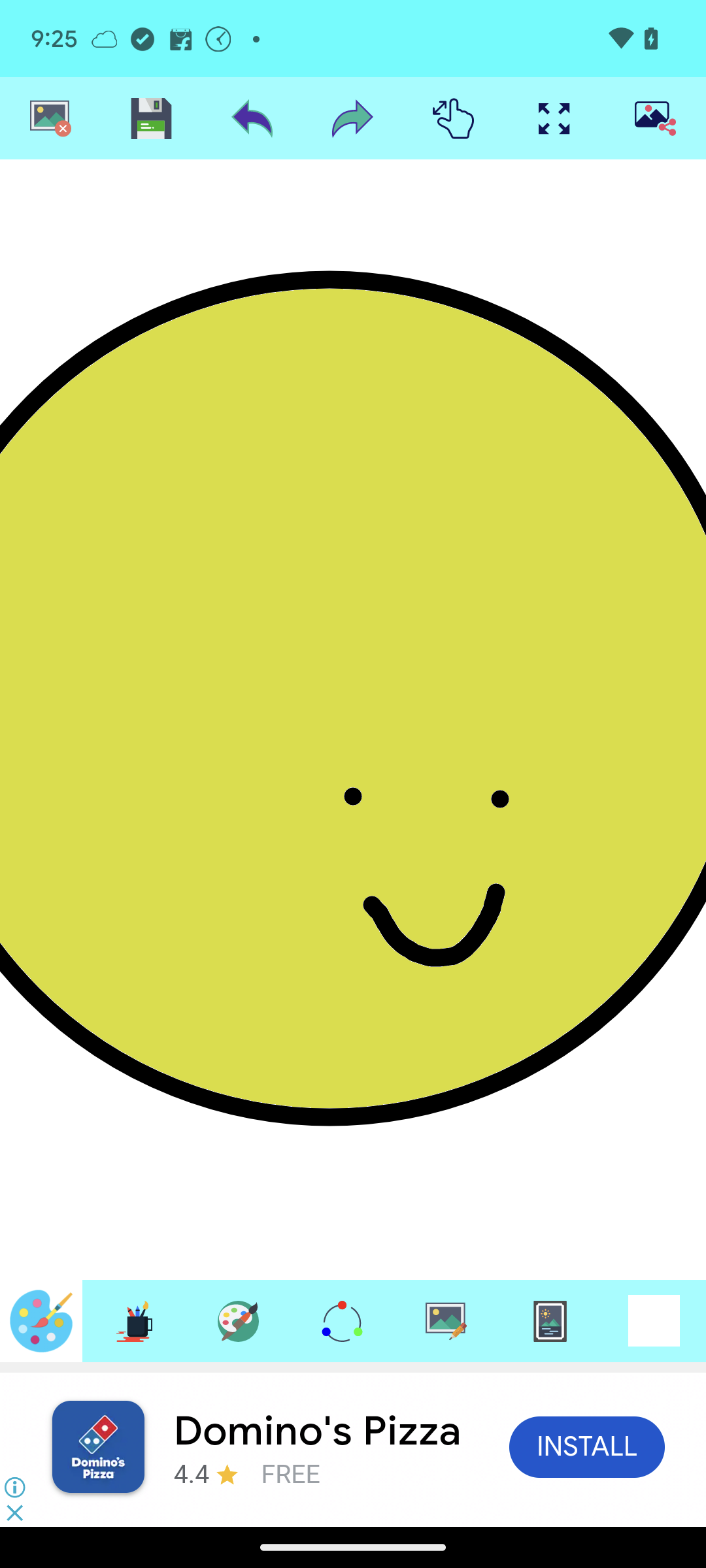} \\
\end{tabular}
\caption{A fill operation in AndroidControl. The canvas changes color while the advertisement below it remains visible in both screenshots.}
\label{fig:smiley_fill}
\end{figure}

In this drawing task, a change in color carries the goal even though the visible text stays the same. The reference is \emph{“Add yellow color to the smiley.”} The user selects a color and taps inside the outline. Figure~\ref{fig:smiley_fill} shows the fill changing from white to yellow, with the eyes, mouth, and surrounding interface in place. Figure~\ref{fig:smiley-frames} shows all nine screens.

With only actions and OCR, the model attributes words from a banner advertisement to the drawing. The final step reads \emph{“After TAP on MIDDLE RIGHT, no new text.”} Earlier entries contain the brush size and \emph{Domino's Pizza}, but neither the smiley nor the chosen color appears in the text history. FLAN-T5-base predicts \emph{“Create a circle with the name ‘Domino's Pizza’ and add it to the circle.”} The action locates the edit on the canvas. Descriptions of the neighboring screenshots supply the missing visual evidence (Section~\ref{sec:layout_data}), and the visual-summary variant predicts \emph{“Add the color yellow to the smiley.”}

\newpage
\subsection{How Much of a Product Name Belongs in the Goal?}
\label{app:bed-comparison}

\begin{figure}[!htbp]
\centering
\includegraphics[viewport=0 1165 1080 1560,clip,width=0.94\columnwidth]{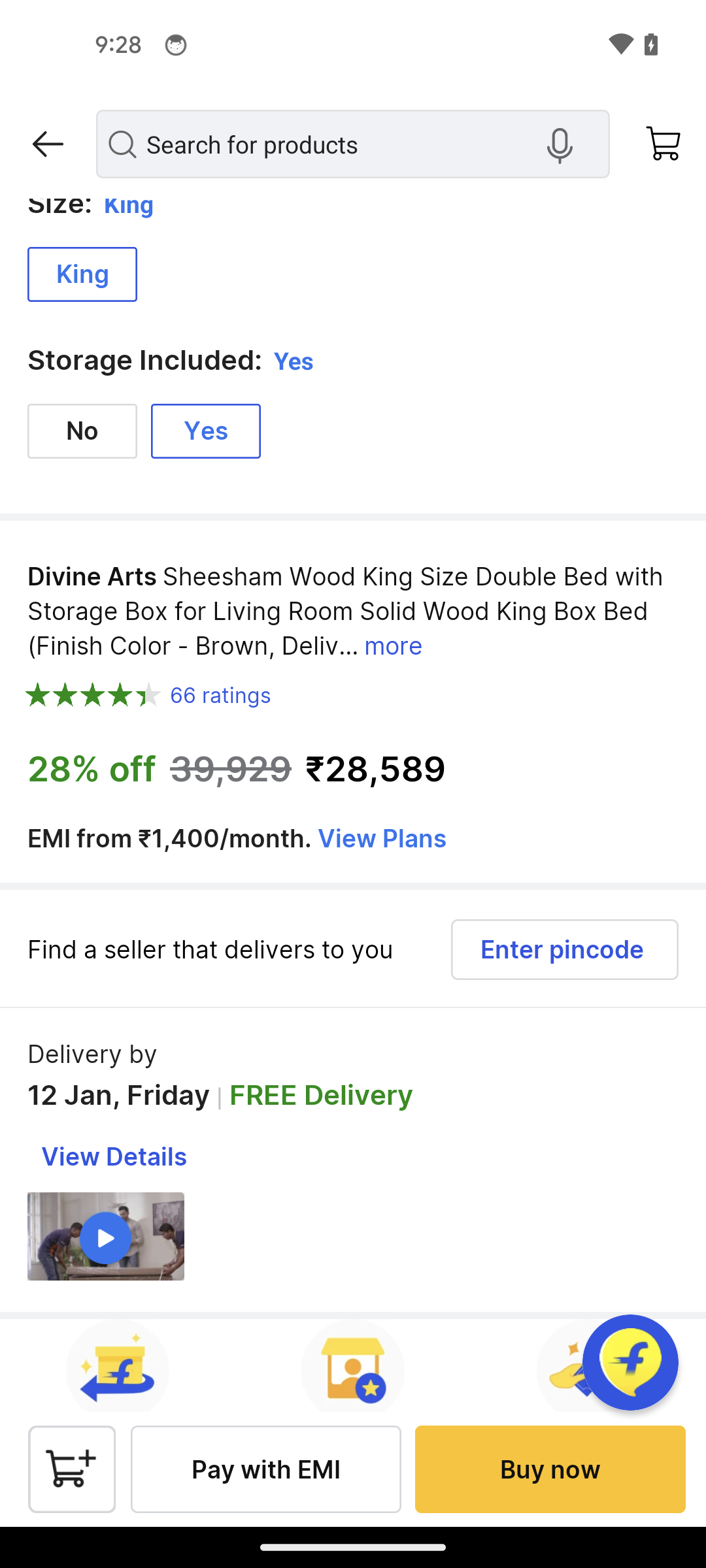}\par
\smallskip
\includegraphics[viewport=0 1260 1080 2100,clip,width=0.94\columnwidth]{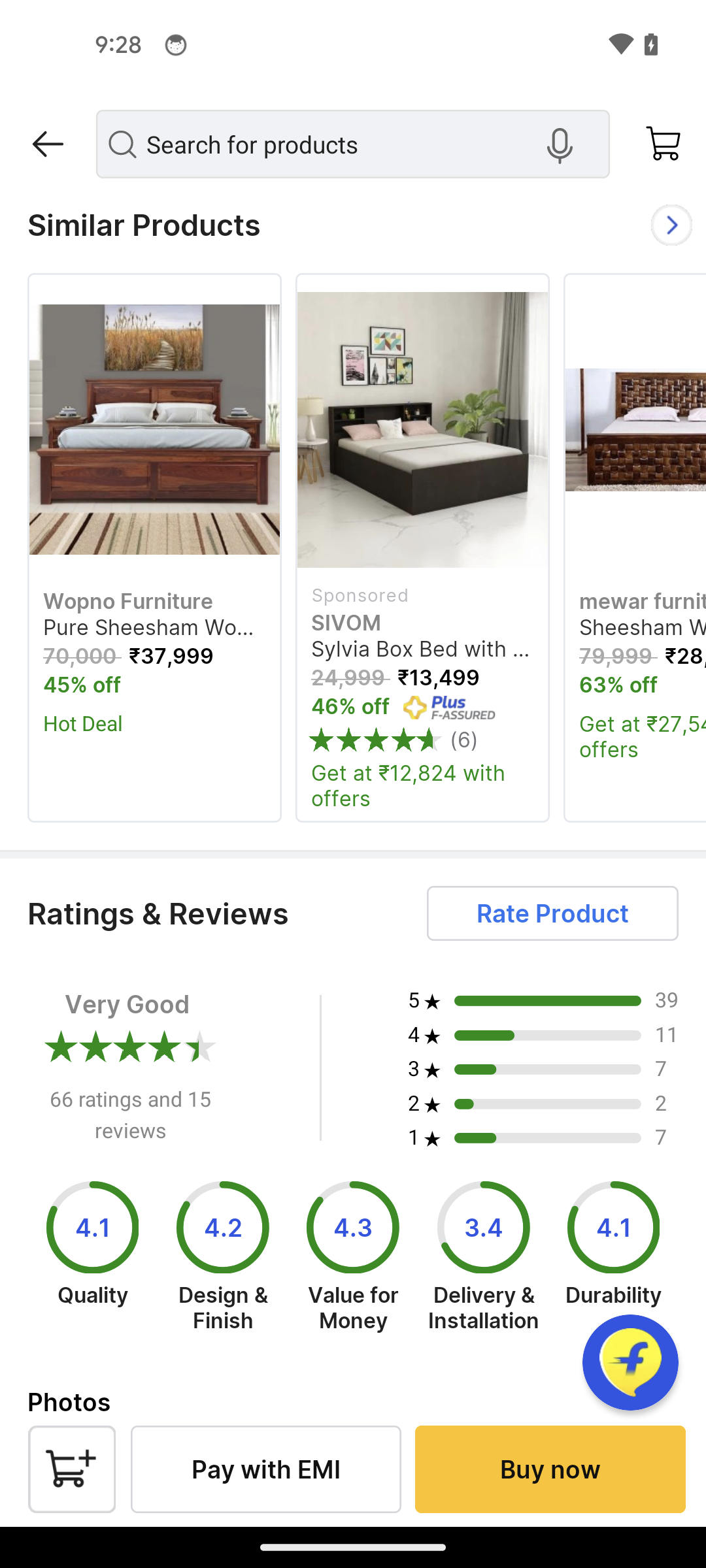}
\caption{The bed is listed at Rs.~28,589 (top). Scrolling to \emph{Similar Products} reveals alternatives at Rs.~37,999 and Rs.~13,499 (bottom).}
\label{fig:bed_comparison}
\end{figure}

Scrolling from a bed listing to the prices of similar products provides evidence of a comparison goal (Figure~\ref{fig:bed_comparison}). The reference is \emph{“Compare the prices of Divine Arts Sheesham wood king-size bed.”} After browsing the search results, the user opens the Divine Arts listing and scrolls to \emph{Similar Products}. The resulting snapshots preserve the original listing and the alternatives alongside their prices (Figure~\ref{fig:bed-frames}).

FLAN-T5-base identifies the comparison and includes product specifications beyond those in the reference. It predicts \emph{“Compare the prices of Divine Arts Sheesham wood king-size double bed with storage box for living room solid wood king-box bed.”} The storage box and living-room description help identify the listing, but the user asks to compare prices. The cricket-bat case illustrates a different error with a similar goal. There the model identifies the product and omits the comparison (Section~\ref{sec:reading_goals}).

\onecolumn
\subsection{Full Trajectories and OCR Updates}
\label{app:full-trajectories}

Each numbered screen is shown as a pair: the original screenshot on the left and its OCR overlay on the right. Both images depict the same time step. Read the numbered pairs from left to right, then top to bottom. The action above each pair led to that screen. Solid green boxes mark text written into the update, and dashed gray boxes mark text matched to the previous screen. Counts give the number of boxes written and the total after OCR cleaning.

\noindent\begin{minipage}{\linewidth}
\captionsetup{type=figure}
\centering
\includegraphics[page=1,width=0.9\linewidth]{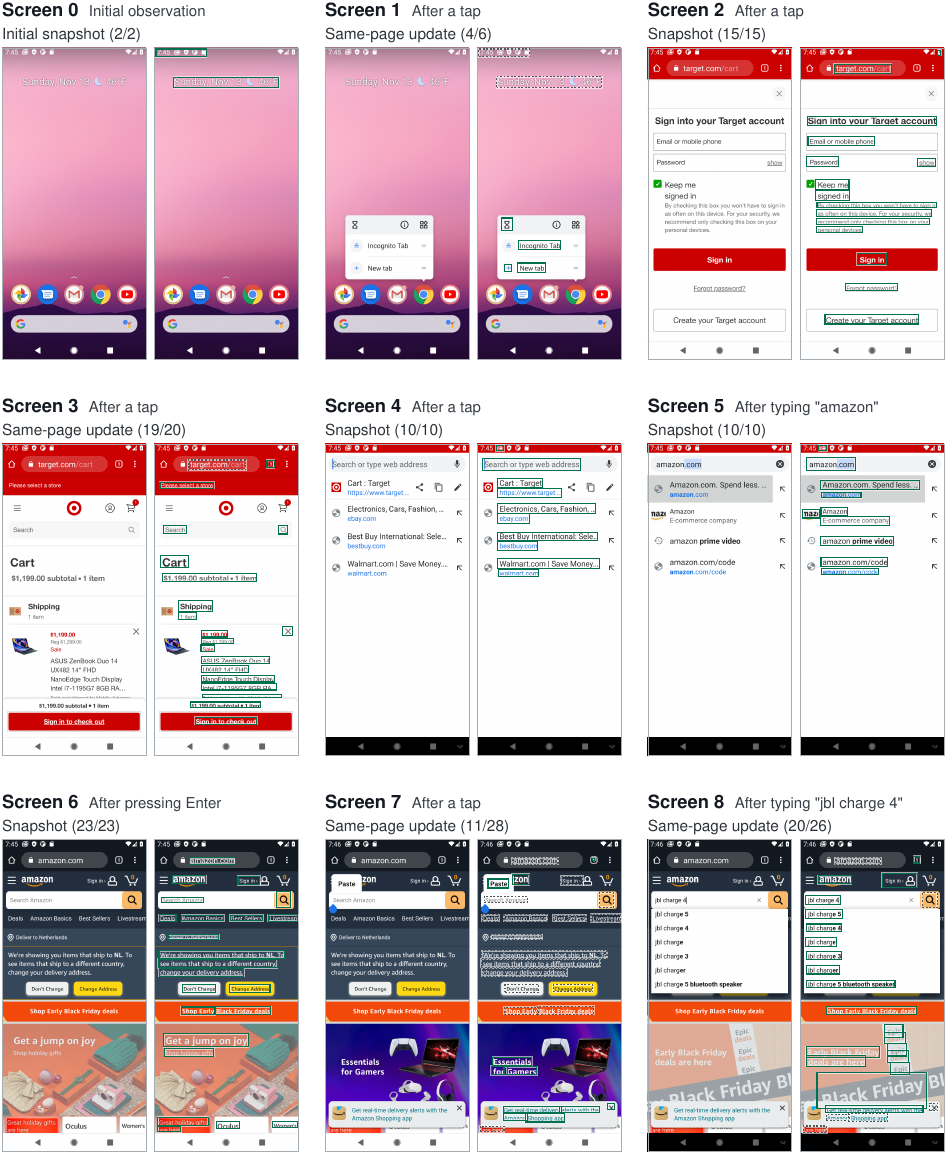}
\caption{AitZ speaker shopping, screens 0--8 (nine original/OCR pairs). Screens 0--1 show the Android home screen and Chrome shortcut menu; screens 2--3 show the previously open Target page. Screens 4--5 show the browser address bar and entry of \emph{amazon}, followed by the Amazon page in screens 6--7. Screen 8 shows the typed query \emph{jbl charge 4} and suggestions including both JBL Charge~4 and Charge~5.}
\label{fig:speaker-frames-first}
\end{minipage}\par

\clearpage
\noindent\begin{minipage}{\linewidth}
\captionsetup{type=figure}
\centering
\includegraphics[page=2,width=\linewidth]{figures/full_trajectories/speaker.pdf}
\caption{AitZ speaker shopping, screens 9--16 (eight original/OCR pairs). Screens 9--10 show Amazon search results; screens 11--15 show the JBL Charge~4 product page. Screen 16 shows the cart containing one speaker after the tap on \emph{Add to Cart} in screen 15. Screens 11--12 have screenshots but no aligned action records; their dotted outlines show OCR detections with recognition confidence of at least 0.8. The model input resumes at screen 13 with a fresh snapshot.}
\label{fig:speaker-frames-last}
\end{minipage}\par

\clearpage
\noindent\begin{minipage}{\linewidth}
\captionsetup{type=figure}
\centering
\includegraphics[page=1,width=\linewidth]{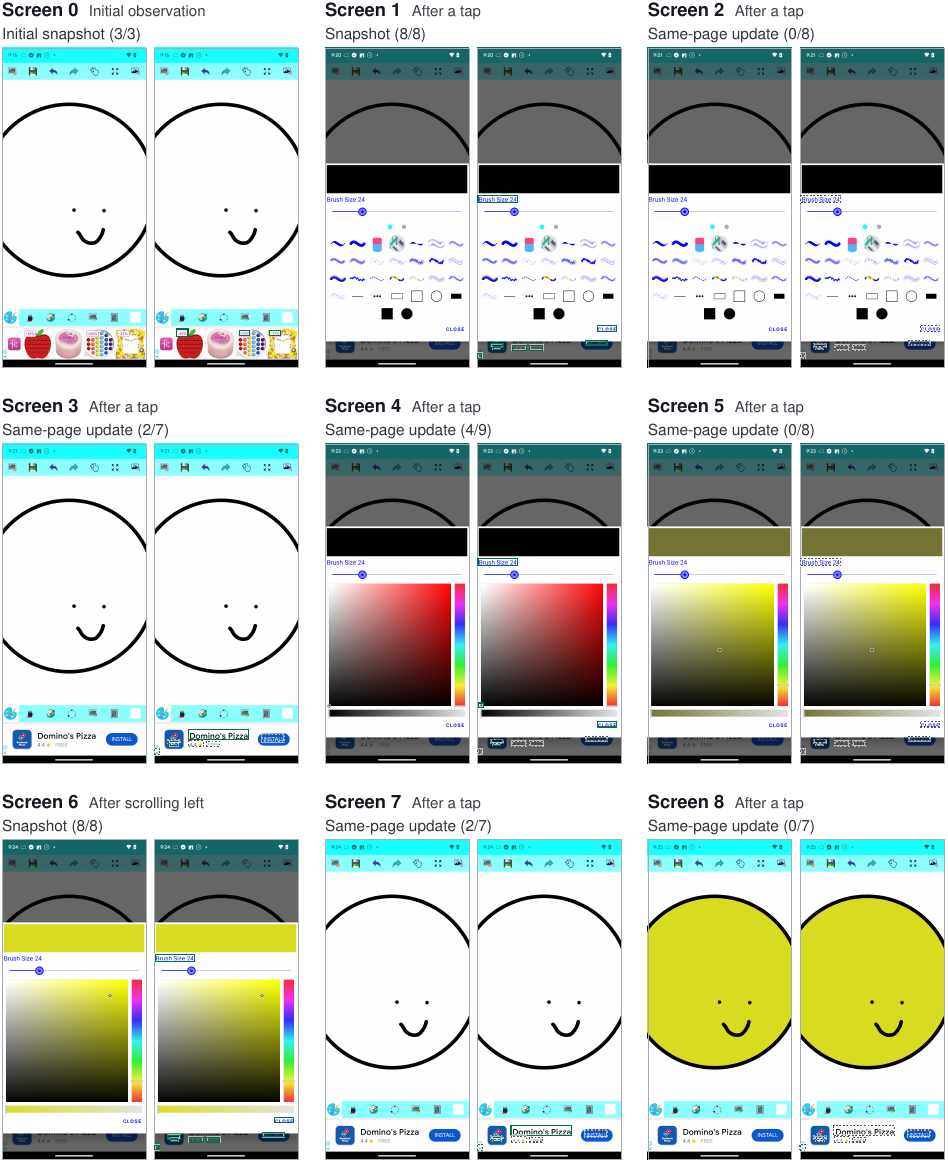}
\caption{AndroidControl smiley fill, screens 0--8. The user opens the drawing controls, selects yellow, and taps inside the smiley. The final fill changes the canvas while all seven OCR boxes match the preceding screen.}
\label{fig:smiley-frames}
\end{minipage}\par

\clearpage
\noindent\begin{minipage}{\linewidth}
\captionsetup{type=figure}
\centering
\includegraphics[page=1,width=\linewidth]{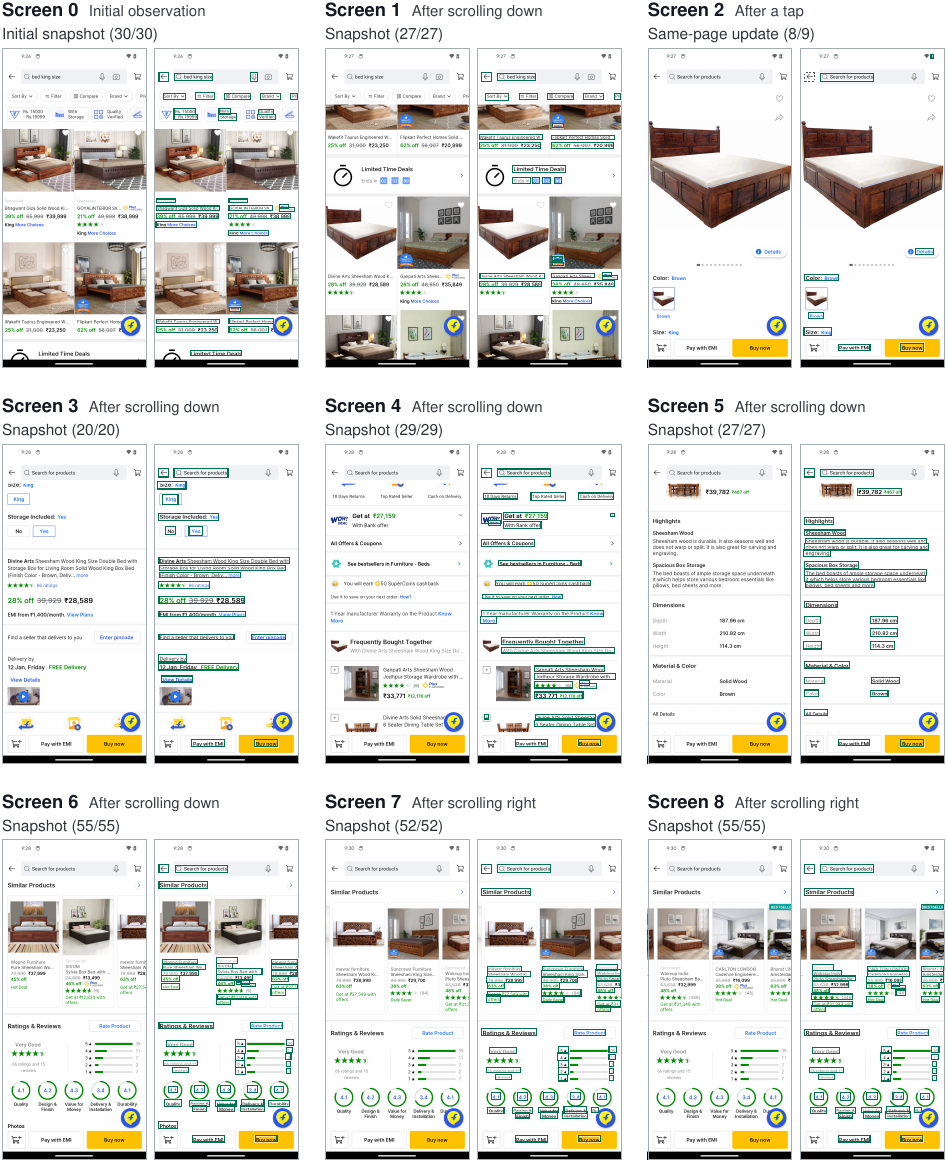}
\caption{AndroidControl bed comparison, screens 0--8. The user opens the Divine Arts bed listing and scrolls through its price, offers, and product details. Horizontal scrolling in \emph{Similar Products} reveals other beds and their prices.}
\label{fig:bed-frames}
\end{minipage}\par

\end{document}